\documentclass[]{fairmeta}
\usepackage[utf8]{inputenc}
\usepackage{amsmath,amssymb,graphicx,booktabs,array,tabularx,enumitem}
\usepackage{lmodern}
\usepackage{float}

\microtypesetup{expansion=false}
\input{macros.tex}


\title{RoamBench: What's Next for VLMs in General Mobility Beyond Arrival?}
\author{\mbox{ZYT AI Team}}
\date{December 21, 2026}
\metadata[Project page]{\url{https://zyt-aim.github.io/ZYT-RoamBench}}
\hypersetup{
  pdftitle={RoamBench: What's Next for VLMs in General Mobility Beyond Arrival?},
  pdfauthor={ZYT AI Team},
  pdfsubject={Technical report}
}
\abstract{\small How close are general vision-language models (VLMs) to supporting the long-horizon mobility needed for autonomous parcel delivery and campus patrol?
We introduce \textbf{\BenchName{}}, a closed-loop benchmark with \Chk{90} real-world scenes reconstructed using 3D Gaussian Splatting.
The scenes span \Chk{eight} venue categories and include over \Chk{950{,}000}\,m$^2$ of walkable space and \Chk{2{,}720} annotated stores.
We group \Chk{12} subtasks into \Chk{four} categories by what users specify, from a route to a survey area.
We test whether models can submit traversable routes from start to goal and revisit places using their own records from a fixed-route replay.
Across \Chk{1{,}755} runs with \Chk{eight} models in \Chk{26} scenes, recorded usage exceeded \Chk{3.5} billion tokens and estimated cumulative runtime was \Chk{4{,}900} hours.
We compare \Chk{seven} of these models under a shared harness.
GPT-6 Astra and Gemini 4 Argon each reach the named store in \Chk{19} of \Chk{21} single-goal episodes.
On a separate shortest-route task, Astra submits valid routes in \Chk{75\%} of episodes and Argon in \Chk{15\%}.
\Chk{Three} of the \Chk{seven} models submit no valid routes.
Even Astra, the best model on memory-guided revisits, completes only \Chk{7} of \Chk{15} requests.
The highest mean floor-plan IoU across \Chk{ten} scenes is \Chk{44.09\%} (Astra).
The strongest models can reach distant goals without navigation fine-tuning, yet none of the \Chk{seven} reliably handles all \Chk{four} request categories.
\par}

\begin{document}
\maketitle
\noindent\begin{minipage}{\linewidth}
\centering
\includegraphics[width=\linewidth]{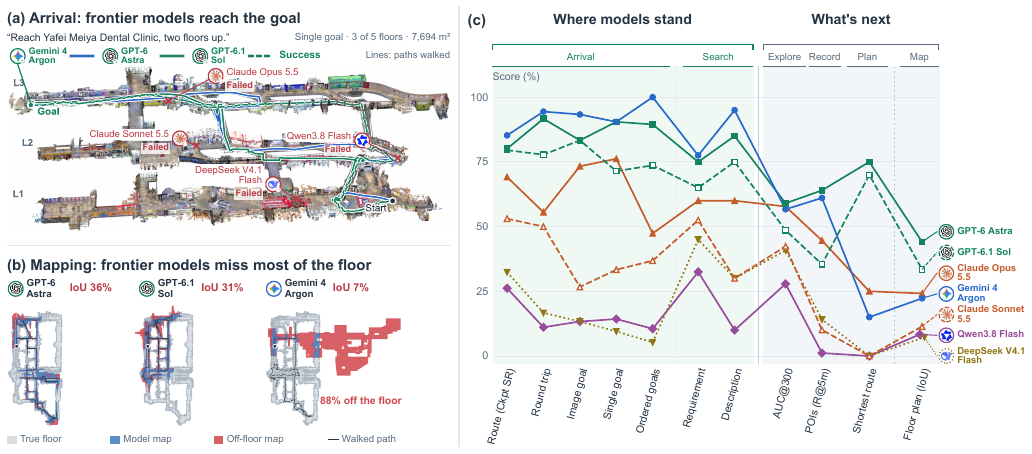}
\captionsetup{hypcap=false,font=footnotesize,skip=4pt}
\captionof{figure}{\textbf{Frontier VLMs already reach their destinations, but beyond arrival they remain weak at exploring and mapping an area.}
(a) Trajectories of the \Chk{three} models that arrive at a destination \Chk{two} floors above the start.
(b) Floor plans from the same \Chk{three} models in single runs on one floor, with IoU computed against the full floor.
(c) Scores of all \Chk{seven} models on selected subtasks: arrival and search (left) show where models stand, and exploration, POI recording, route planning, and mapping (right) show what comes next.
The connecting lines are for readability only, as the columns use different metrics defined in Sec.~\ref{sec:tr-metrics}.}
\label{fig:tr-teaser}
\end{minipage}\par
\clearpage
\pdfbookmark[0]{Contents}{tr-contents}
\tableofcontents
\clearpage
\section{Introduction}
\label{sec:tr-introduction}
Autonomous parcel delivery and campus patrol require robots to navigate large, varied environments over long distances.
A robot must identify destinations, choose traversable routes, and remember how to return.
It may also need to build maps from its observations for later use.
Robots rely on these same skills when they alternate between navigation and manipulation to tidy rooms or restock shelves.
We call the ability of a single system to meet these varied navigation demands \emph{general mobility}.

General vision-language models (VLMs) can help robots interpret open-ended requests.
Choosing a destination that meets a user's needs may require world knowledge, while planning a trip with several stops may require breaking the request into subtasks.
NaVid \cite{zhang2024navid} and NaVILA \cite{cheng2025navila} build on general VLMs, using navigation data to train specialized mobility models.
NavGPT \cite{zhou2024navgpt} and MIP \cite{zhou2026takecontrol} instead use general models for mobility without task-specific fine-tuning.
Evaluating general VLMs directly helps identify which mobility skills they already possess and which may require specialized training or additional system support.
Which aspects of long-horizon mobility can general VLMs already handle reliably, and where do they still struggle as users delegate more decisions to them?

Navigation models already perform well on some short tasks.
On R2R \cite{anderson2018r2r}, SRDF \cite{wang2025srdf} achieves a success weighted by path length (SPL) score of \Chk{78\%}, exceeding the human score of \Chk{76\%}.
AECNav \cite{liu2026aecnav} also reports high success rates on ObjectNav \cite{batra2020objectnav} in HM3D \cite{ramakrishnan2021hm3d} scenes.
For longer journeys, I2O2I-Nav \cite{shu2026i2o2inav} and LHPR-VLN \cite{song2025lhprvln} combine several arrival stages into a single task.
Both report low success rates for completing all stages.
Even when a robot reaches a destination, a later request may require it to return using observations from the first journey.
Arrival scores alone cannot establish how well a model executes a route or whether it produces accurate spatial outputs for later use.
These outputs include traversable routes, inventories of points of interest (POIs), and floor plans.

A journey can be long even when it has a single destination.
Reaching a store in a large mall, for example, may require traversing several corridors and changing floors.
The indoor scans in Matterport3D \cite{chang2017matterport3d} and HM3D \cite{ramakrishnan2021hm3d} average about \Chk{340} and \Chk{110}\,m$^2$ of walkable area per scene, respectively.
Recent benchmarks such as POINav \cite{gong2026poinav} reconstruct larger venues using 3D Gaussian Splatting (3DGS) \cite{kerbl20233d}.
To support varied requests, we also need scenes with diverse layouts and a high density of reachable POIs.
POI annotations and scene geometry provide ground truth for checking spatial outputs.

We introduce \BenchName{} to evaluate how general VLMs handle long-horizon mobility requests in 3DGS reconstructions of large real-world venues.
The less the user specifies, the more decisions the model must make.
We organize requests into \Chk{four} categories on this basis.
In Route Execution, the user provides a route, whereas in Explicit-Goal Navigation, the model chooses how to reach a specified destination.
Grounded Search asks the model to identify a destination from a description or need, while Area Survey specifies a region to explore and the spatial output to produce.

Our shared harness supports closed-loop navigation, in which each action shapes subsequent observations and early errors can affect later decisions.
Available information, tools, and budgets vary by subtask.
Beyond scoring goal arrival, we check submitted routes, POI inventories, and floor plans against annotated targets and scene geometry.
We test whether each model can revisit destinations using the text memory and POI inventory it built during a fixed-route replay.
Figure~\ref{fig:tr-teaser} contrasts strong arrival performance with weaker exploration and mapping.
This paper evaluates mobility only, leaving tasks that combine mobility and manipulation to future work.

\noindent\textbf{Contributions.}
\begin{itemize}
    \item Scene set of \Chk{90} large real-world 3DGS scenes in \Chk{eight} venue categories, with more than \Chk{950{,}000}\,m$^2$ of walkable area, \Chk{2{,}720} annotated stores, and geometric ground truth.
    \item \Chk{Four} request categories with \Chk{12} subtasks covering goal arrival, route submission, exploration, and the construction and use of spatial records, with outcomes checked against annotations and scene geometry.
    \item Evaluation of \Chk{seven} general VLMs under a shared harness. Even models with high arrival rates struggle to build and use spatial records, and the validity of their submitted routes varies widely.
\end{itemize}

\section{Related Work}
\label{sec:tr-related-work}

\subsection{Models for Mobility}
\label{sec:tr-mobility-models}

Specialized mobility models adapt general VLMs using navigation data to output actions or waypoint trajectories.
NaVid \cite{zhang2024navid} is trained for instruction-following navigation, whereas Qwen-RobotNav \cite{qwen2026robotnav}, LightNav-0 \cite{lightorigins2026lightnav0}, and ABot-N1 \cite{gong2026abotn1} are trained for several navigation tasks, including object search and target tracking.
Such adaptation can require substantial training data and may weaken pretrained vision-language capabilities.
Qwen-RobotNav, for example, uses \Chk{15.6M} samples, including vision-language data to help preserve language understanding and open-world perception.

An alternative uses general models without navigation fine-tuning to reason over observations and select actions or tool calls.
NavGPT \cite{zhou2024navgpt} scored below trained models on R2R, but the gap has narrowed with newer foundation models and harnesses.
In the minimal-interface setting of MIP \cite{zhou2026takecontrol}, models receive monocular images and select primitive actions.
On a fixed R2R-CE subset, GPT-6 Astra achieves \Chk{75.7\%} SR compared with \Chk{46.0\%} for GPT-5.5.
MIP's strongest models also score higher than the published baselines included in the paper.
Harnesses such as AgenticNav \cite{li2026agenticnav}, NavHarness \cite{zhao2026navharness}, and NavGPT-3 \cite{zhou2026navgpt3} provide tools for action execution and memory management.
NavGPT-3 can also delegate execution to a trained navigation policy.
Here, we evaluate \Chk{seven} general VLMs without navigation fine-tuning under a shared harness.

\subsection{Mobility Benchmarks}
\label{sec:tr-mobility-benchmarks}

Table~\ref{tab:tr-related-comparison} compares mobility benchmarks by evaluation setting, task coverage, output checks, and scenes.

\begin{table}[!htbp]
\centering
\caption{\textbf{Comparison with mobility benchmarks.}
Free motion: the model moves with low-level actions rather than between captured viewpoints.
Area is the total scene area under each source's definition, and POIs the number of annotated POIs (\checkmark{}: count not reported; ours: stores only).
$^{\dagger}$ The VLM only plans; trained navigation models execute the plans.
$^{\ddagger}$ Scenes are reused from an existing dataset, and areas are derived from its statistics.
$^{\ast}$ Number of cities or districts.}
\label{tab:tr-related-comparison}
\footnotesize
\setlength{\tabcolsep}{1.5pt}
\def\tY{\checkmark}%
\def\tB{$\pmb{\checkmark}$}%
\def\tN{\textcolor{black!35}{$\times$}}%
\def\tD{\textcolor{black!35}{--}}%
\def\tH#1#2{\begin{tabular}[b]{@{}c@{}}#1\\#2\end{tabular}}%
\ifdefined\RelatedTableBox\else\newsavebox{\RelatedTableBox}\fi
\sbox{\RelatedTableBox}{%
\begin{tabular}{@{}l c cc cccc ccc cc r r c@{}}
\toprule
 & & \multicolumn{2}{c}{Evaluation} & \multicolumn{4}{c}{Request category} & \multicolumn{3}{c}{Result checked} & \multicolumn{5}{c}{Scenes} \\
\cmidrule(lr){3-4}\cmidrule(lr){5-8}\cmidrule(lr){9-11}\cmidrule(l){12-16}
Benchmark & Year & \tH{General}{VLMs} & \tH{Free}{motion} & \tH{Route}{Execution} & \tH{Explicit-Goal}{Navigation} & \tH{Grounded}{Search} & \tH{Area}{Survey} & Arrival & \tH{Returned}{route} & \tH{Returned}{map} & Indoor & Outdoor & \# & \tH{Area}{(m$^2$)} & POIs \\
\midrule
R2R \cite{anderson2018r2r} & \Chk{2018} & \tN & \tN & \tY & \tN & \tN & \tN & \tY & \tN & \tN & \tY & \tN & \Chk{90$^{\ddagger}$} & \Chk{30k} & \tN \\
RxR \cite{ku2020rxr} & \Chk{2020} & \tN & \tN & \tY & \tN & \tN & \tN & \tY & \tN & \tN & \tY & \tN & \Chk{90$^{\ddagger}$} & \Chk{30k} & \tN \\
VLN-CE \cite{krantz2020vlnce} & \Chk{2020} & \tN & \tY & \tY & \tN & \tN & \tN & \tY & \tN & \tN & \tY & \tN & \tD$^{\ddagger}$ & \Chk{$\leq$30k} & \tN \\
HM3D-OVON \cite{yokoyama2024hm3dovon} & \Chk{2024} & \tN & \tY & \tN & \tY & \tN & \tN & \tY & \tN & \tN & \tY & \tN & \Chk{181$^{\ddagger}$} & \Chk{$\approx$21k} & \tN \\
GOAT-Bench \cite{khanna2024goatbench} & \Chk{2024} & \tN & \tY & \tN & \tY & \tY & \tN & \tY & \tN & \tN & \tY & \tN & \Chk{181$^{\ddagger}$} & \Chk{$\approx$21k} & \tN \\
CitySeeker \cite{wang2026cityseeker} & \Chk{2026} & \tY & \tN & \tN & \tY & \tY & \tN & \tY & \tN & \tN & \tN & \tY & \Chk{8$^{\ast}$} & \tD & \tY \\
360CityArena \cite{watanabe2026360cityarena} & \Chk{2026} & \tY & \tN & \tY & \tY & \tN & \tN & \tY & \tN & \tN & \tN & \tY & \Chk{1$^{\ast}$} & \tD & \tN \\
UrbanGround \cite{ju2026urbanground} & \Chk{2026} & \tY & \tY & \tY & \tY & \tY & \tN & \tY & \tN & \tN & \tN & \tY & \Chk{1$^{\ast}$} & \tD & \tN \\
POINav \cite{gong2026poinav} & \Chk{2026} & \tN & \tY & \tN & \tY & \tN & \tN & \tY & \tN & \tN & \tN & \tY & \Chk{11} & \Chk{126k} & \Chk{163} \\
ABotN-PointBench \cite{gong2026abotn1} & \Chk{2026} & \tN & \tY & \tN & \tY & \tN & \tN & \tY & \tN & \tN & \tY & \tY & \Chk{31} & \tD & \tN \\
INSIGHT-Bench \cite{lightorigins2026lightnav0} & \Chk{2026} & \tN & \tY & \tN & \tY & \tN & \tN & \tY & \tN & \tN & \tY & \tY & \Chk{210$^{\ddagger}$} & \tD & \tN \\
I2O2I-Nav \cite{shu2026i2o2inav} & \Chk{2026} & \tY$^{\dagger}$ & \tY & \tY & \tY & \tN & \tN & \tY & \tN & \tN & \tY & \tY & \Chk{20} & \Chk{116k} & \tN \\
\textbf{\BenchName{} (ours)} & \textbf{\Chk{2026}} & \tB & \tB & \tB & \tB & \tB & \tB & \tB & \tB & \tB & \tB & \tB & \textbf{\Chk{90}} & \textbf{\Chk{950k+}} & \textbf{\Chk{2.7k}} \\
\bottomrule
\end{tabular}}%
\ifdim\wd\RelatedTableBox>\textwidth
\resizebox{\textwidth}{!}{\usebox{\RelatedTableBox}}%
\else
\usebox{\RelatedTableBox}%
\fi
\end{table}

Closed-loop evaluation with local movement control captures how errors in path execution affect later observations and decisions.
Open-loop video question answering in VSI-Bench \cite{yang2024vsibench} cannot capture these effects.
In CitySeeker \cite{wang2026cityseeker} and 360CityArena \cite{watanabe2026360cityarena}, models select among captured street viewpoints.
These choices change subsequent views, but the graph interface bypasses low-level path execution.
E3VS-Bench \cite{sakamoto2026e3vsbench} uses camera translation and rotation for closed-loop visual search and question answering.
MIP \cite{zhou2026takecontrol} and UrbanGround \cite{ju2026urbanground} evaluate closed-loop navigation with local movement control in 3D scenes.
UrbanGround finds that strong performance on local questions does not guarantee reliable long-range navigation.

Most benchmarks in Table~\ref{tab:tr-related-comparison} evaluate goal arrival but differ in how they specify the route or destination.
R2R \cite{anderson2018r2r}, RxR \cite{ku2020rxr}, and VLN-CE \cite{krantz2020vlnce} provide route instructions, while ObjectNav \cite{batra2020objectnav} and HM3D-OVON \cite{yokoyama2024hm3dovon} specify object categories.
InstanceImageNav \cite{krantz2022instanceimagenav} supplies a goal image, and CitySeeker \cite{wang2026cityseeker} includes requests expressed as implicit needs.
Strong performance on single goals, such as that of SRDF \cite{wang2025srdf} on R2R, does not guarantee success across a sequence of goals.
GOAT-Bench \cite{khanna2024goatbench}, LHPR-VLN \cite{song2025lhprvln}, and I2O2I-Nav \cite{shu2026i2o2inav} combine multiple targets in one episode and score arrival at each stage.
On GOAT-Bench, for example, NavHarness \cite{zhao2026navharness} achieves \Chk{83.7\%} per-goal success but only \Chk{36.9\%} full-sequence success.
Arrival scores still leave the accuracy of submitted routes and spatial records untested.
OpenEQA \cite{majumdar2024openeqa} evaluates text answers about an environment, whereas Blueprint-Bench \cite{petersson2025blueprintbench} and Video2Mental \cite{zhu2026video2mental} score floor plans and routes in open loop, without capturing errors induced by a model's own exploration policy.
Theory of Space \cite{zhang2026theoryofspace} and SpatialScout \cite{zhang2026spatialscout} evaluate cognitive maps or object locations after closed-loop exploration, but do so in procedurally generated or simulated indoor environments.
\BenchName{} brings closed-loop exploration to large reconstructed real-world scenes and checks submitted routes, POI inventories, and floor plans against annotations and scene geometry.
To our knowledge, no prior benchmark combines closed-loop movement in reconstructed real-world scenes with geometric verification of submitted routes and maps.

\subsection{Scenes}
\label{sec:tr-related-scenes}

\begin{figure}[!ht]
\centering
\includegraphics[width=\linewidth]{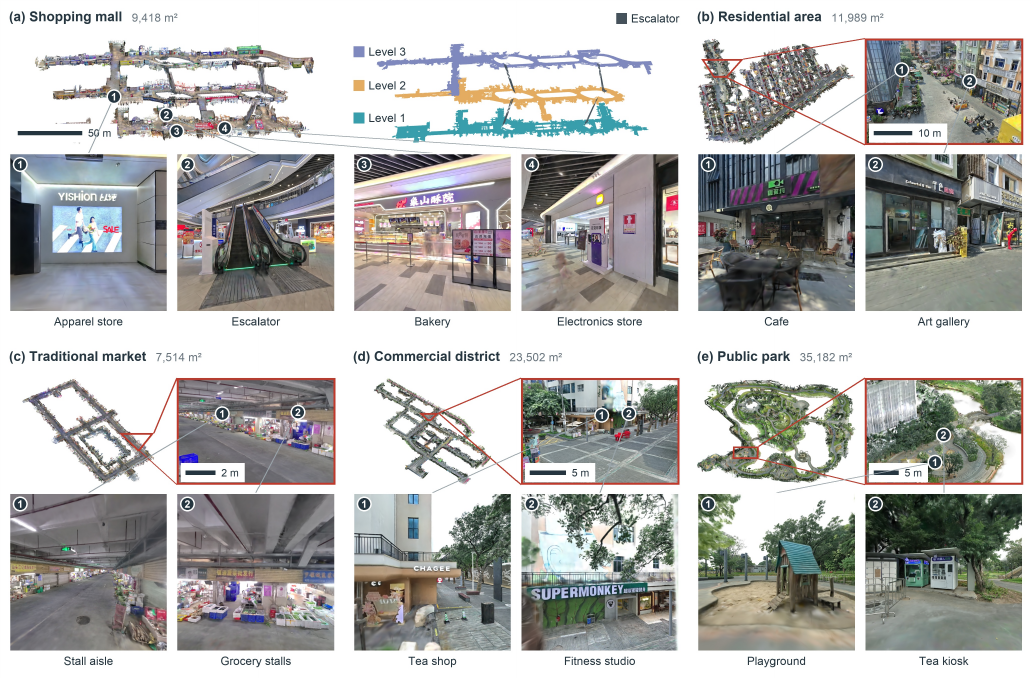}
\caption{\textbf{Representative scenes.}
(a) A multi-level shopping mall shown as its 3DGS reconstruction (left) and NavMesh (right), with \Chk{three} levels separated vertically for display.
(b)--(e) Scenes from four other venue categories, each shown as a full-scene overview (left) and a close-up of the red-outlined region (right).
Numbered markers locate the egocentric views below.}
\label{fig:tr-scene-assets}
\end{figure}

Large scenes support the extended travel and exploration needed to evaluate long-horizon mobility tasks.
Indoor scan datasets such as Matterport3D \cite{chang2017matterport3d} and HM3D \cite{ramakrishnan2021hm3d} cover building interiors, with the largest HM3D scene spanning about \Chk{2{,}200}\,m$^2$ of floor area.
More recent 3DGS benchmarks capture larger sites: POINav \cite{gong2026poinav} reconstructs \Chk{11} outdoor commercial districts, and I2O2I-Nav \cite{shu2026i2o2inav} reconstructs \Chk{20} linked indoor--outdoor venues.

Our collection provides more than \Chk{950{,}000}\,m$^2$ of walkable area, compared with roughly \Chk{30{,}000}\,m$^2$ of navigable area across the \Chk{90} buildings in Matterport3D \cite{ramakrishnan2021hm3d}.
Malls, markets, and commercial districts with dense clusters of stores account for \Chk{more than half} of our venues.
The collection contains \Chk{2{,}720} annotated stores, while POINav reports \Chk{163} distinct POIs.
These stores serve as targets for multi-stop trips and need-based searches.
During area surveys, models record their names and locations.
None of the other benchmarks in Table~\ref{tab:tr-related-comparison} spans all \Chk{four} request categories or verifies a model-submitted route or map.

\FloatBarrier

\section{\BenchName{}: Scenes and Tasks}
\label{sec:tr-benchmark}
\BenchName{} evaluates models in closed loop in reconstructed real-world scenes.
Each episode consists of a natural-language instruction, a scene, a start pose, and the ground truth used for scoring; a run is the execution of one episode by one model.

\subsection{Scenes and Ground Truth}
\label{sec:tr-scenes}
\BenchName{} contains \Chk{90} reconstructed real-world scenes across \Chk{eight} venue categories, with \Chk{22} multi-floor scenes and \Chk{2{,}720} annotated stores.
The median walkable area is \Chk{8{,}596}\,m$^2$, the largest scene spans \Chk{43{,}572.46}\,m$^2$, and the total area is \Chk{953{,}250}\,m$^2$.
These areas measure the horizontal projection of the walkable NavMesh, summed over floors for multi-floor scenes.
Table~\ref{tab:tr-scene-statistics} summarizes the inventory, and Figure~\ref{fig:tr-scene-assets} shows representative reconstructions.
\begin{table}[htbp]
\centering
\caption{\textbf{Scenes of \BenchName{}.}
Area is the horizontal area of the walkable NavMesh region, summed over floors in multi-floor scenes.}
\label{tab:tr-scene-statistics}
\footnotesize
\setlength{\tabcolsep}{3.4pt}
\renewcommand{\arraystretch}{1.1}
\begin{NiceTabular}{@{}lrrrrr@{}}
\toprule
 & & \multicolumn{2}{c}{Area (m$^2$)} & & \\
\cmidrule(lr){3-4}
Venue category & Scenes & Median & Total & Multi-floor & Stores \\
\midrule
Shopping malls & \Chk{31} & \Chk{7{,}656} & \Chk{234{,}502} & \Chk{17} & \Chk{934} \\
Commercial districts & \Chk{11} & \Chk{13{,}885} & \Chk{142{,}406} & \Chk{2} & \Chk{387} \\
Traditional markets & \Chk{6} & \Chk{8{,}044} & \Chk{46{,}692} & \Chk{0} & \Chk{479} \\
Residential areas & \Chk{7} & \Chk{8{,}956} & \Chk{70{,}549} & \Chk{0} & \Chk{755} \\
Tourist attractions & \Chk{4} & \Chk{7{,}549} & \Chk{29{,}591} & \Chk{0} & \Chk{82} \\
Public parks & \Chk{12} & \Chk{28{,}862} & \Chk{327{,}578} & \Chk{1} & \Chk{44} \\
Parking lots & \Chk{8} & \Chk{5{,}754} & \Chk{62{,}554} & \Chk{2} & \Chk{3} \\
Office and factory sites & \Chk{11} & \Chk{550} & \Chk{39{,}376} & \Chk{0} & \Chk{36} \\
\midrule
Total & \Chk{90} & \Chk{8{,}596} & \Chk{953{,}250} & \Chk{22} & \Chk{2{,}720} \\
\bottomrule
\end{NiceTabular}
\end{table}

\paragraph{Capture and reconstruction.}
We scan venues with a handheld XGRIDS K2, traversing each passage twice in opposite directions and at different heights to improve visual coverage.
From these scans we reconstruct aligned 3D Gaussian Splatting (3DGS) representations and triangle meshes.
For large sites, we register overlapping sub-scans using at least three non-collinear control points and transform them into Habitat-Sim coordinates.
We then anonymize faces and license plates and manually remove blurred or floating artifacts.
Visual observations are rendered from the 3DGS representation, whereas Recast \cite{recastnavigation} generates the walkable navigation mesh from the triangle mesh.
Annotators inspect each NavMesh, remove false connections across non-traversable space, and block entrances to incompletely scanned regions.
The resulting surface governs motion and geometric scoring but does not guarantee clearance for a physical robot of arbitrary width.

\paragraph{POI annotation.}
Annotated POIs include stores, stairs, escalators, elevators, restrooms, directional signs, and benches.
We render RGB and depth views from different positions and headings across the walkable area.
SAM~3.1 \cite{carion2025sam3} proposes candidate masks from class prompts.
A VLM checks class labels and boundaries in the full images and reads store names and aliases.
Using depth and camera parameters, we back-project the masks into scene coordinates, fit sign surfaces across views, and construct triangle-mesh surfaces for facilities.
We combine semantic and geometric information to merge observations of each instance across views.
For store signs, we match observations by name and spatial proximity and review the matches visually.
Each instance has a name, a class, and a finite triangle-mesh surface.
Annotators correct these instances and add missing ones before task construction and scoring.
Detailed venue descriptions are reserved for Appendix~\ref{app:tr-scene-atlas}.

\begin{figure}[!t]
\centering
\includegraphics[width=\linewidth]{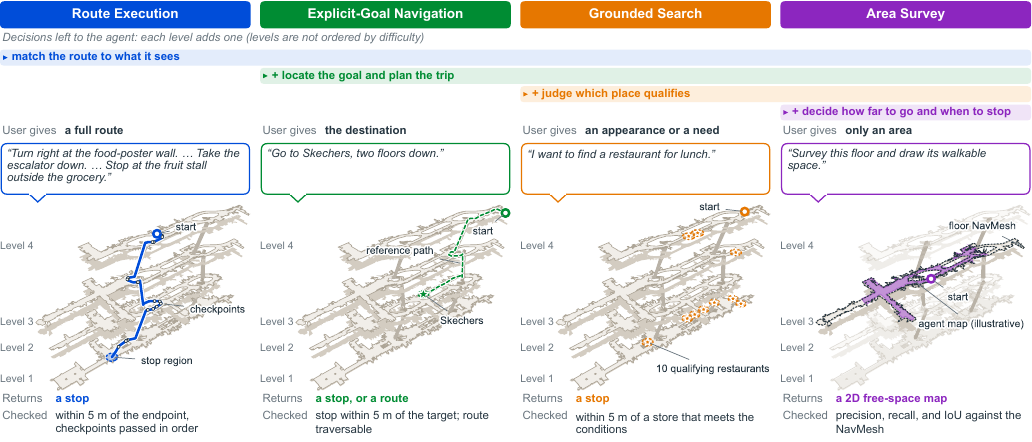}
\caption{\textbf{Four request categories, ordered by the decisions left to the model.}
From left to right, each category specifies less and delegates one more type of decision to the model.
Each column illustrates an example request in the same multi-level mall and shows how arrival or the floor plan is evaluated.
Dashed marks are evaluation-only references that the model never receives.
Area Survey is illustrated by its \Sub{Floor plan} subtask, drawn schematically.}
\label{fig:tr-delegation-levels}
\end{figure}

\subsection{Request Categories}
\label{sec:tr-request-categories}
The four request categories differ in the decisions left to the model (Figure~\ref{fig:tr-delegation-levels}).
\textbf{Route Execution} supplies a route in language, requiring the model to connect instructions to visual landmarks and execute the specified sequence.
\textbf{Explicit-Goal Navigation} specifies the destination while leaving route selection to the model.
\textbf{Grounded Search} describes an appearance or a need, requiring the model to identify a qualifying destination as well as navigate to it.
\textbf{Area Survey} specifies an area and a spatial output, leaving the model to determine what to explore and record.
These categories organize the benchmark's requests; their subtasks also vary the information supplied and the form of the evaluated output, as specified in Sec.~\ref{sec:tr-information-protocols}.

Together, these categories comprise twelve subtasks: one in Route Execution, five in Explicit-Goal Navigation, two in Grounded Search, and four in Area Survey.
Depending on the subtask, we evaluate an executed trajectory, a submitted route, a POI inventory, a sequence of revisits, or a floor plan.
We score submitted spatial representations separately from the trajectories used to construct them.

\begin{figure}[!t]
\centering
\includegraphics[width=\textwidth]{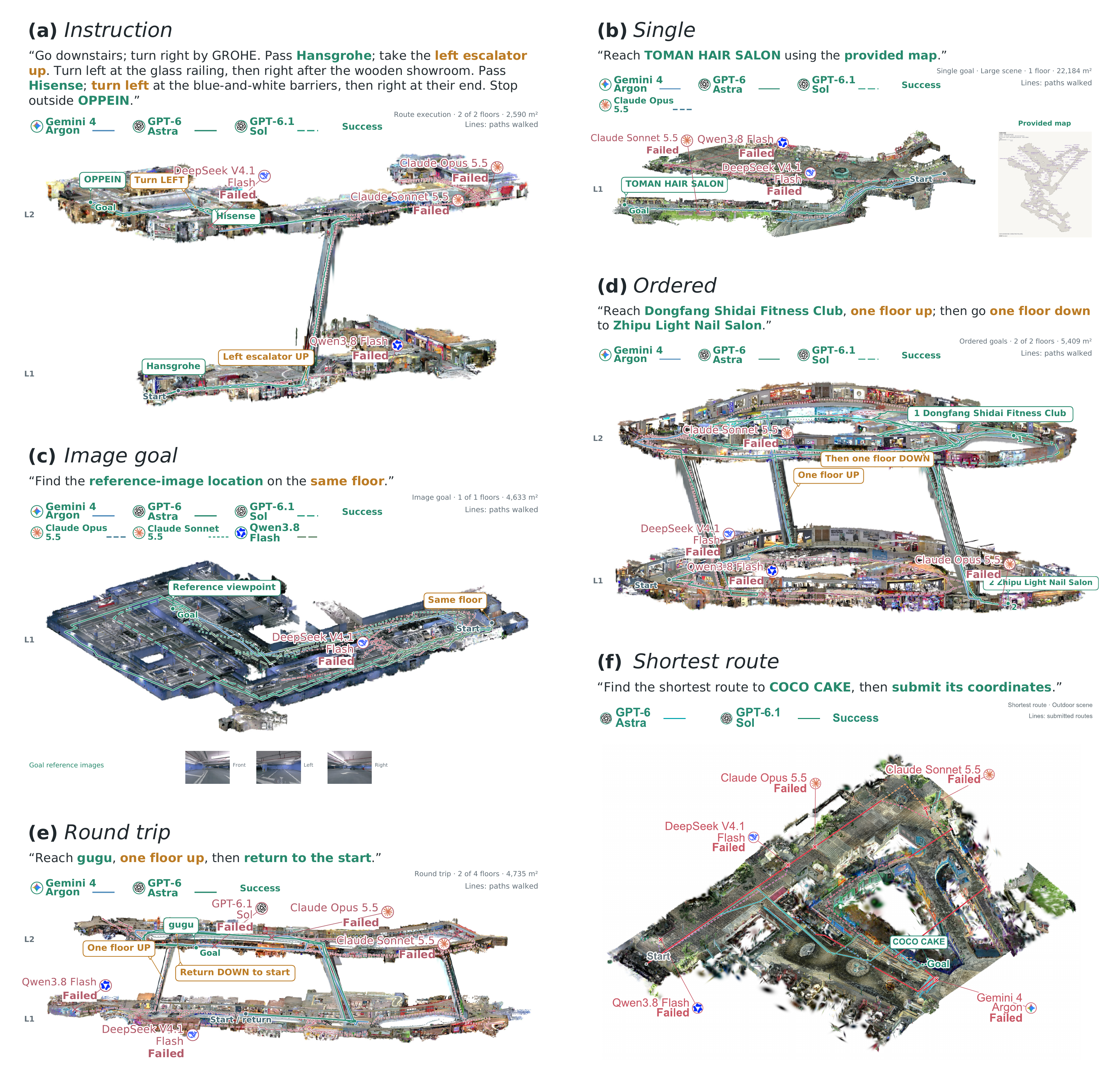}
\caption{\textbf{Examples of the six navigation subtasks.}
(a) \Sub{Instruction}: follow a specified route through landmarks, turns, and floor transitions.
(b) \Sub{Single}: reach a named store in a large single-floor scene using a reference top-down map.
(c) \Sub{Image goal}: locate the viewpoint of three reference images on the starting floor, without matching the reference heading.
(d) \Sub{Ordered}: visit the first store upstairs, then descend to the second store.
(e) \Sub{Round trip}: reach a named store one floor above the start, then return to the original start.
(f) \Sub{Shortest route}: explore and submit the shortest traversable route from the original start to a named goal.
Panels (a)--(e) show executed trajectories, with dark gray dotted reference routes and red crosses marking unsuccessful runs' stopping positions.
Panel (f) shows submitted routes, with non-traversable segments in red.}
\label{fig:tr-navigation-task-overview}
\end{figure}

\subsection{Task and Episode Construction}
\label{sec:tr-task-construction}

\subsubsection{Route Execution and Explicit-Goal Navigation}
\label{sec:tr-navigation-construction}
\Sub{Instruction}, the sole Route Execution subtask, provides step-by-step directions past landmarks such as stores, escalators, and exits.
Hidden checkpoints track whether the model follows the prescribed route in order, including its turns and floor transitions.
Reaching the endpoint alone is insufficient.

The five Explicit-Goal Navigation subtasks specify the destination while varying the required behavior (Figure~\ref{fig:tr-navigation-task-overview}).
\Sub{Single} requests arrival at one named store.
\Sub{Image goal} replaces the store name with three reference views and requests arrival near their camera position.
In \Sub{Ordered}, the model must visit two named stores in sequence and keep track of the pending destination.
In \Sub{Round trip}, it must visit a store and return to the original start without further route guidance.
In \Sub{Shortest route}, the model explores the scene and submits a traversable route from the original start to a named goal.
The submitted route may differ from the exploratory trajectory.

\paragraph{Episode construction.}
We generate and review instructions against views along a reference route.
Instruction routes contain at least four turns or complete floor transitions in total.
Start poses and reachable image-goal viewpoints undergo visual review, while named-POI reachability is verified against the annotated target surfaces.
We classify a scene as large if its largest floor has at least \Chk{5{,}500}\,m$^2$ of walkable area and as small otherwise.
All four arrival subtasks exclude large multi-floor scenes.
\Sub{Ordered} and \Sub{Round trip} also exclude large single-floor scenes.
Named-POI arrival excludes parks and parking lots, while \Sub{Instruction} requires visually verified, reachable landmarks.
Sampling distance and start-clearance thresholds appear in Appendix~\ref{app:tr-navigation-details}; these construction routes determine episode difficulty and decision budgets, whereas the path-efficiency references in Sec.~\ref{sec:tr-path-efficiency-metrics} are computed for the evaluated endpoints.

\begin{figure}[!t]
  \centering
  \includegraphics[width=\textwidth]{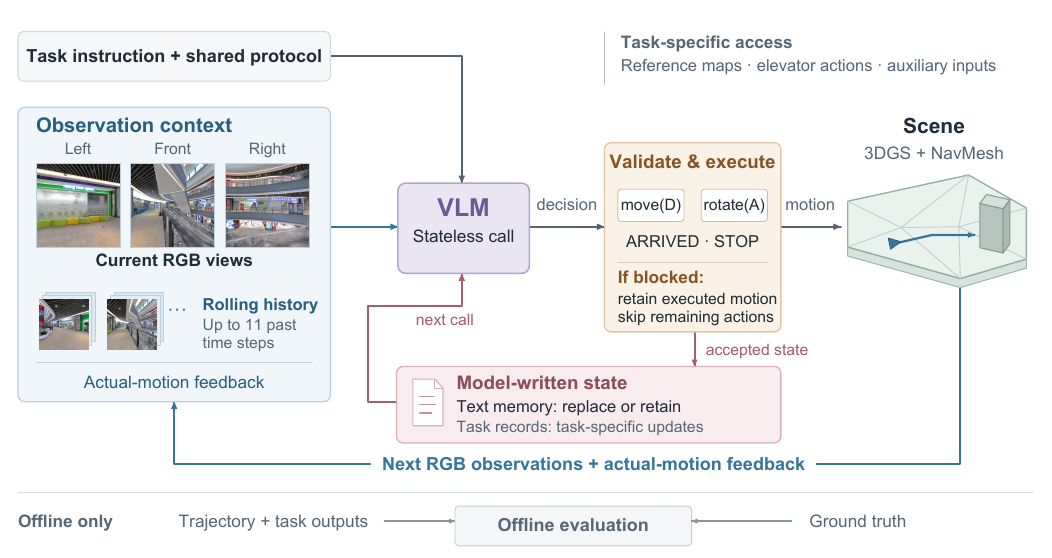}
  \caption{Shared harness. Task-specific information, tools, and budgets are specified by each experimental condition.}
  \label{fig:tr-shared-harness}
\end{figure}

\subsubsection{Grounded Search}
\label{sec:tr-search-construction}
\Sub{Description-guided} search asks the model to locate a store from its visual appearance.
For each episode, we select an annotated store with a clearly identifiable entrance and render three views near it.
After confirming that the store and entrance are visible, a VLM generates a description containing the store category, at least one entrance cue, and at least one cue from the surroundings.
The description is checked against the views; candidates with missing cues or an unrecognizable entrance are rejected.
Target and neighboring store names are omitted while other visible text and appearance cues are retained, and the construction views themselves are withheld during evaluation.

\Sub{Requirement-guided} search asks the model to find any store satisfying a stated user need.
A language model proposes needs and qualifying stores from annotated store names and aliases without access to scene images.
We retain only matches clearly supported by the annotations, discard uncertain matches, and deduplicate entries referring to the same physical store.
Each episode has at least two distinct qualifying targets reachable in the same connected NavMesh region.
The request omits store names and locations, and any qualifying target can satisfy it.
Appendix~\ref{app:tr-search-details} specifies how we sample starts and define target regions.

\subsubsection{Area Survey}
\label{sec:tr-survey-construction}
Area Survey evaluates exploration alongside the construction, retention, and downstream use of spatial records across four subtasks, treating distinct floors of a multi-floor venue as separate episodes.

\paragraph{Free exploration.}
Each episode fixes the scene version, verified store annotations, target floor, start pose, and NavMesh.
The model explores the reachable floor region and records POI names and estimated coordinates.
It chooses its path, when to update the inventory, and when to stop.
Omitted POIs can therefore stem from incomplete exploration or from failures in recognition, localization, or record retention.

\paragraph{Fixed-route memory.}
One prerecorded reference trajectory per floor is replayed identically across models under three localization conditions (A--C, defined in Sec.~\ref{sec:tr-information-protocols}) while each model maintains its own POI inventory.
Fixing the observed trajectory isolates spatial-record construction and localization from differences in exploration paths.

\paragraph{Memory-guided revisit.}
Each floor has one single-target episode and two three-target episodes, all starting from the reference route's initial pose.
The ordered and unordered variants share the same three goals.
Each model starts each variant with an independent copy of the text memory and POI inventory it produced under fixed-route condition C.
Targets must be annotated on that floor and identifiable in the replay frames.
All models receive the same requests, even if a model omitted a target from its inventory.

\paragraph{Floor plan.}
Episodes cover markets, shopping malls, parking lots, and urban districts.
Each fixes a target floor, start pose, and connected NavMesh region for evaluation.
Starting with an empty map, the model represents observed walkable space as two-dimensional metric polygons and may revise them during exploration.
We evaluate both the final map geometry and the immediate effect of edits to existing regions.

\section{Evaluation Framework}
\label{sec:tr-evaluation}

\subsection{Shared Harness}
\label{sec:tr-harness}
All models interact through a shared harness that maintains context across stateless model calls.
At decision $t$, the harness supplies the current observation $o_t$, visual history $h_t$, and text memory $m_t$.
The model returns an action sequence $a_t$ and updated memory $m_{t+1}$.
The harness executes $a_t$ before assembling the next input.
Figure~\ref{fig:tr-shared-harness} illustrates this interface.
Within a subtask and information condition, models receive the same types of observations, feedback, and permitted tools.

\paragraph{Observation and execution.}
In the primary configuration, models receive synchronized front, left, and right RGB views, a bounded visual history, and feedback on executed motion.
They issue ordered sequences of relative translations and rotations, along with task-specific commands to declare arrival or terminate the run.
The model interprets the scene and selects local actions, while the harness constrains motion to the NavMesh.
If a translation is blocked, the executor retains the completed displacement and skips the remaining actions in that decision.
The next input reports the actual motion and includes observations from the resulting pose.

\paragraph{Memory and spatial outputs.}
Models use persistent text memory to retain information after images leave the history window.
A new string replaces the previous text in full, while omitting the field preserves it.
Exploration tasks also accept pose estimates, POI inventories, submitted routes, and free-space polygons.
The harness stores these outputs under each task's update rules without using evaluation ground truth to correct their content or coordinates.
Because persistent POI records are stored separately from free-form text memory, text compression never erases the inventory.
Camera parameters, history sampling, action syntax, memory compression, and tool accounting are detailed in Appendix~\ref{app:tr-harness-details}.

\subsection{Information Access and Execution Protocols}
\label{sec:tr-information-protocols}
Task prompts specify the objective, permitted reference inputs, required outputs, and termination criteria.
Models receive evaluation annotations or reference geometry only when a task explicitly provides them.
We distinguish a reference top-down map, a model-submitted map, and a ground-truth pose.

\paragraph{Route Execution and Explicit-Goal Navigation.}
\Sub{Instruction} provides no global map.
In small scenes, all four arrival subtasks provide relative floor hints.
In eligible large single-floor scenes, \Sub{Single} and \Sub{Image goal} provide a top-down map that models can refresh on request.
The map shows walkable space, stores, and the model's position and heading at the latest refresh.
It provides no route.
For \Sub{Image goal}, it also marks the reference camera location.
In \Sub{Shortest route}, models receive the original start, current position and heading, and latest saved route but no top-down map.
Each submission replaces the entire route with a sequence of world-$XZ$ points.
The harness gives no feedback on route traversability or optimality.

Goal distance is never disclosed during navigation.
\Sub{Single}, \Sub{Image goal}, and \Sub{Instruction} end on \Act{STOP} or when the run reaches its execution limits.
\Sub{Ordered} and \Sub{Round trip} require an \Act{ARRIVED} declaration at each stage and a \Act{STOP} after the final stage.
Each declaration records the current pose without revealing whether arrival succeeded.
Decision budgets scale with the full construction-route length across all stages; budget rules, declaration matching, and termination edge cases appear in Appendix~\ref{app:tr-navigation-details}.

\paragraph{Grounded Search.}
Search prompts omit global maps, POI annotations, and the views used to draft store descriptions.
In malls, prompts indicate whether the target is on the starting floor or specify both floors.
Both search subtasks require an explicit \Act{STOP} and omit intermediate \Act{ARRIVED} declarations.
Exhausting the decision budget (Appendix~\ref{app:tr-search-details}) without issuing \Act{STOP} counts as failure even near a qualifying store.

\paragraph{Area Survey.}
All four Area Survey subtasks provide the initial position and heading but withhold annotated POI names and coordinates, the NavMesh, and the reference evaluation map.
Only fixed-route condition C provides the current ground-truth pose during interaction.
In \Sub{Free exploration}, the model selects actions and updates its POI inventory until it issues \Act{STOP} or exhausts its decision budget.
An early stop does not imply complete coverage.

In \Sub{Fixed-route memory}, the harness controls replay and starts each model--route--condition run with empty text memory and an empty inventory.
It logs proposed actions and \Act{STOP} commands without changing or ending the replay.
Table~\ref{tab:tr-localization-inputs} summarizes the three localization conditions.
\begin{table}[htbp]
\centering
\caption{Localization inputs for \Sub{Fixed-route memory}. Each successive condition adds information.}
\label{tab:tr-localization-inputs}
\small
\begin{tabularx}{\linewidth}{@{}l>{\raggedright\arraybackslash}X@{}}
\toprule
Condition & Model inputs \\
\midrule
A & Initial pose, RGB history, motion descriptions, the model's previous pose estimates, and memory. \\
B & A plus structured feedback on requested and executed portions of the reference trajectory, including measured relative displacement after collisions. \\
C & B plus current ground-truth position and heading. POI ground truth remains withheld. \\
\bottomrule
\end{tabularx}
\end{table}

In \Sub{Memory-guided revisit}, the model receives the condition-B input fields with feedback from its own actions.
Each variant starts with an independent copy of the model's saved condition-C memory and inventory, so updates cannot carry over between variants.
Subject to decision and travel budgets and a target-floor constraint, the model must track visit progress itself and issue \Act{STOP} at the final target.

In \Sub{Floor plan}, the model adds, replaces, or deletes polygons by persistent ID in a coordinate frame anchored at the start pose.
It can view its submitted polygons without overlays of its true trajectory or current position.
A run ends when the online coverage proxy is satisfied, the model issues its third cumulative \Act{STOP}, or the run reaches the decision limit.
Before the coverage criterion is met, a stop request may prompt a continuation message.
This gives coarse feedback on exploration without revealing numeric coverage, reference geometry, or uncovered regions.
Termination does not certify map accuracy (Appendix~\ref{app:tr-survey-details}).

\subsection{Metrics and Aggregation}
\label{sec:tr-metrics}
Metrics evaluate the output required by each subtask; success in one family is not interchangeable with success in another.
Navigation and search SR, checkpoint SR, and CPSR use a 0--100 scale, while SPL uses a 0--1 scale.
Area Survey metrics below are defined as ratios; result tables may display them as percentages, with map-revision changes expressed in percentage points.
We do not average these heterogeneous metrics into a single benchmark score.

\paragraph{Arrival success.}
\label{sec:tr-arrival-metrics}
For navigation run $i$, let $s_{ij}\in\{0,1\}$ indicate success at stage $j$, and let $n_i$ be the number of stages.
The stage-averaged score and full-task success indicator are
\begin{equation}
S_i=\frac{1}{n_i}\sum_{j=1}^{n_i}s_{ij},\qquad
C_i=\prod_{j=1}^{n_i}s_{ij},\qquad
\mathrm{SR}=\frac{100}{M}\sum_{i=1}^{M}S_i,
\label{eq:tr-navigation-sr}
\end{equation}
where $M$ is the number of scorable runs included in the metric.
\Sub{Single} and \Sub{Image goal} have one stage; \Sub{Ordered} and \Sub{Round trip} have two.
POI arrival uses the horizontal distance to the nearest point on the projected annotated sign surface, whereas image-goal arrival uses the horizontal distance to the reference camera position.
Both require a distance of at most \Chk{5}\,m and a traversable position on the target floor in the target's connected NavMesh region.
Return arrival instead uses the three-dimensional Euclidean distance to the original start, with the same \Chk{5}\,m threshold and connectivity requirement.
Goal visibility and heading agreement are not required.
Single-goal tasks evaluate the terminal position; multistage tasks match arrival declarations to stages and impose an additional final-stage stopping condition (Appendix~\ref{app:tr-navigation-details}).

For Grounded Search, let $g_i=1$ when the run explicitly stops in a connected walkable region containing at least one qualifying target.
Let $d_i$ be the minimum horizontal distance from the stopping position to the projected annotated surfaces of qualifying targets in that region.
The binary success indicator is $S_i=1$ if $g_i=1$ and $d_i\leq5\,\mathrm{m}$, and zero otherwise; SR follows Eq.~\eqref{eq:tr-navigation-sr}.
The described store is the sole target for \Sub{Description-guided} search; any approved match can satisfy \Sub{Requirement-guided} search.

\paragraph{Route execution and blocked motion.}
For \Sub{Instruction}, let $K_i$ be the number of ordered checkpoints and $k_i$ the number passed consecutively before the first miss.
Checkpoint success rate is
\begin{equation}
\mathrm{SR}_{\mathrm{ckp}}=\frac{100}{M}\sum_{i=1}^{M}\frac{k_i}{K_i}.
\label{eq:tr-checkpoint-sr}
\end{equation}
Reaching the endpoint alone does not establish successful execution of the instructed route.
Collision-penalized success rate discounts each run's progress or success by its blocked-decision fraction $\rho_i$:
\begin{equation}
\mathrm{CPSR}=\frac{100}{M}\sum_{i=1}^{M}b_i(1-\rho_i).
\label{eq:tr-cpsr}
\end{equation}
For \Sub{Instruction}, $b_i=k_i/K_i$ and we compute $\rho_i$ from the start through the last consecutively completed checkpoint.
For arrival and search tasks that report CPSR, $b_i=S_i$ and $\rho_i$ covers all executed decisions in the run.
Each decision containing one or more blocked moves counts at most once, and CPSR is omitted for submitted shortest routes.

\paragraph{Path efficiency and submitted routes.}
\label{sec:tr-path-efficiency-metrics}
We use success weighted by path length (SPL) \cite{anderson2018evaluation} in the form
\begin{equation}
\mathrm{SPL}=\frac{1}{M}\sum_{i=1}^{M}w_i\frac{D_i}{\max(D_i,P_i)},
\label{eq:tr-spl}
\end{equation}
where $w_i\in\{0,1\}$ is the relevant success indicator, $D_i$ is the reference length, and $P_i$ is the evaluated length in meters.
Failed runs receive zero directly.
Table~\ref{tab:tr-navigation-efficiency} distinguishes walking, return, and submitted-route efficiency.
Walking SPL applies only to \Sub{Single} and \Sub{Image goal} in the large single-floor subset with reference-map access.
Return SPL uses full-task success, so completing only one stage contributes zero.
Its reference remains within a corridor around the outbound trajectory rather than using an unobserved shortcut.
\begin{table}[htbp]
\centering
\small
\caption{Success indicators and path lengths used in navigation efficiency metrics. All lengths are measured in meters.}
\label{tab:tr-navigation-efficiency}
\begin{tabularx}{\textwidth}{@{}>{\raggedright\arraybackslash}p{0.16\textwidth}>{\raggedright\arraybackslash}p{0.12\textwidth}YY@{}}
\toprule
\textbf{Metric} & \textbf{Success indicator $w_i$} & \textbf{Evaluated length $P_i$} & \textbf{Reference length $D_i$} \\
\midrule
Walking SPL &
$s_{i1}$ &
Actual trajectory length from the start to the terminal position &
Reference length from the same start to the actual successful stopping position \\
\addlinespace
Return SPL ($\mathrm{R}_{\mathrm{spl}}$) &
$C_i$ &
Actual return trajectory length, beginning at the valid outbound arrival declaration matched during scoring &
Reference length from that position to the original start, restricted to a corridor extending 10\,m on each side of the outbound trajectory on each floor \\
\addlinespace
Submitted-route SPL &
$v_i$ &
Submitted route's 3D length along the NavMesh surface, including elevation changes &
NavMesh shortest-path length from the original start to the actual submitted endpoint \\
\bottomrule
\end{tabularx}
\end{table}

For \Sub{Shortest route}, $v_i=1$ only if the last effective submission matches the start, remains continuously traversable, satisfies the endpoint-arrival condition, and admits a finite reference distance.
We compute SR using Eq.~\eqref{eq:tr-navigation-sr} with $S_i=v_i$.
Submitted-route SPL uses the route's three-dimensional length along the NavMesh and excludes exploratory motion.
In \Sub{Description-guided} search, SPL combines binary search success, actual distance traveled, and the shortest NavMesh distance from the start to the acceptable target region.
Appendices~\ref{app:tr-navigation-details} and~\ref{app:tr-search-details} specify reference-planning constraints and how we handle unavailable values.

\begin{figure}[!t]
\centering
\includegraphics[width=\linewidth]{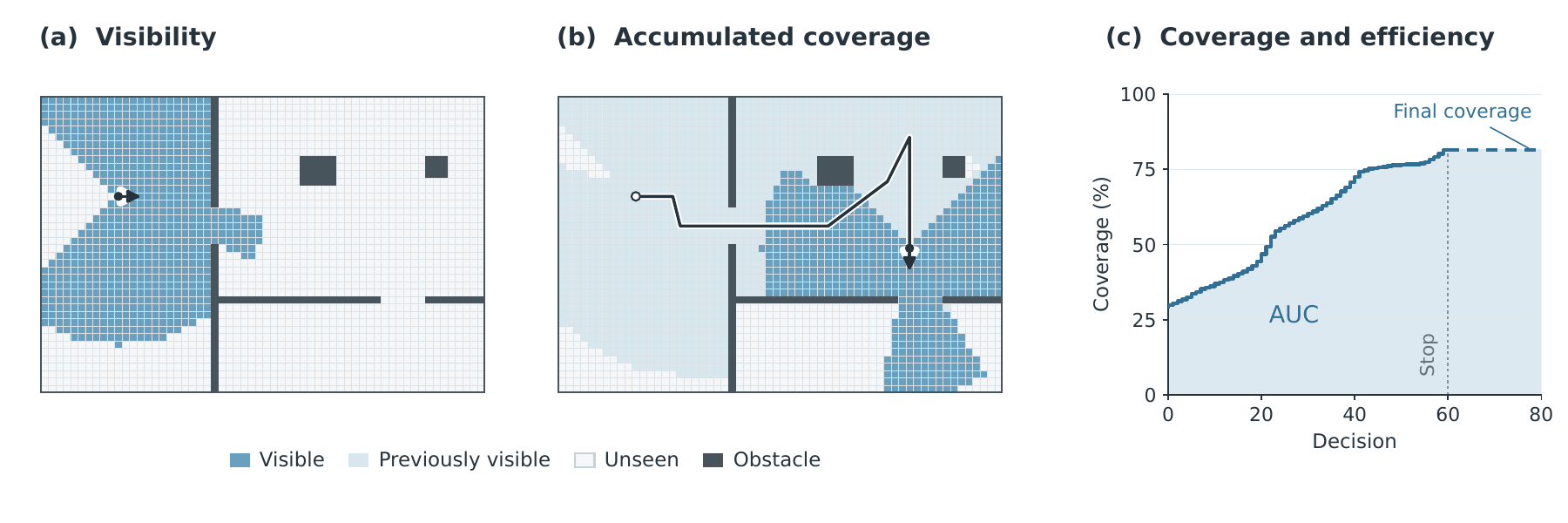}
\caption{\textbf{Exploration coverage and efficiency.}
(a) Visibility; (b) accumulated coverage; (c) mean coverage with the final value held constant after normal early termination.
This synthetic example uses one observation pose per decision; its budget and stopping point are illustrative.}
\label{fig:tr-survey-coverage}
\end{figure}

\paragraph{Exploration coverage and efficiency.}
\label{sec:tr-coverage-metrics}
For \Sub{Free exploration}, let $\Omega$ be the valid grid cells in the reachable region on the target floor.
A visibility proxy determines cells visible from the initial pose and the poses sampled during translation and rotation.
Coverage after decision $k$ is
\begin{equation}
C(k)=\frac{|V_{\leq k}|}{|\Omega|},
\label{eq:tr-coverage}
\end{equation}
where $V_{\leq k}$ is the union of all cells visible up to that decision, including the initial view.
Final coverage measures the explored extent.
To compare discovery efficiency, we also evaluate coverage at common travel-distance and decision budgets and its mean over those budgets, denoted AUC@$L$ and AUC@$K$, respectively:
\begin{equation}
\mathrm{AUC}@L=\frac{1}{L}\int_0^L C_d(\ell)\,d\ell,
\qquad
\mathrm{AUC}@K=\frac{1}{K}\sum_{k=1}^{K}C(k),
\label{eq:tr-coverage-auc}
\end{equation}
where $C_d(\ell)$ denotes accumulated coverage after traveling distance $\ell$.
After normal early termination, coverage remains at its final value for the rest of the comparison budget, retaining the fixed denominator (Figure~\ref{fig:tr-survey-coverage}).
This geometric visibility proxy does not guarantee that a store sign is legible in the rendered images.
Appendix~\ref{app:tr-survey-details} gives the discretization and comparison budgets.

\paragraph{POI inventory recall.}
\label{sec:tr-poi-recall}
For free exploration and fixed-route memory, we evaluate the final POI inventory.
Let $G$ contain all valid annotated stores in the evaluation region.
A predicted record must match a store in both name and location.
For a predicted world-$XZ$ position $p$ and the projected annotated sign surface $R_g$ of store $g$, location error is
\begin{equation}
e(p,g)=\min_{u\in R_g}\|p-u\|_2,\qquad
\mathrm{Recall}@\tau=\frac{|M_\tau|}{|G|},
\label{eq:tr-poi-recall}
\end{equation}
where $M_\tau$ contains stores matched one-to-one under name equivalence and $e(p,g)\leq\tau$, for $\tau\in\{2\,\mathrm{m},5\,\mathrm{m}\}$.
Coordinates are evaluated without alignment, and $R_g$ represents a sign surface rather than the store footprint.
The denominator includes unobserved stores, so recall reflects exploration, recognition, localization, and retention together.
We omit POI precision and F1 because annotations may still omit valid stores after manual review; an unmatched prediction therefore does not establish a false positive.
Appendix~\ref{app:tr-survey-details} specifies name matching and assignment ties.

\paragraph{Revisit success and spatial completion.}
\label{sec:tr-revisit-metrics}
For $N$ scorable revisit runs, let $S_i^{\mathrm{rev}}$ and $Q_i$ indicate full-task success and spatial completion:
\begin{equation}
\mathrm{SR}=\frac{1}{N}\sum_{i=1}^{N}S_i^{\mathrm{rev}},\qquad
\mathrm{SC}=\frac{1}{N}\sum_{i=1}^{N}Q_i.
\label{eq:tr-revisit}
\end{equation}
A valid arrival declaration must occur on the target floor and within \Chk{5}\,m NavMesh geodesic distance of the target's fixed POI anchor.
Full-task success requires all targets to be declared in a permitted order and an explicit \Act{STOP} within the final accepted goal's arrival region, subject to the floor and travel-budget constraints.
Partial completion gives no SR credit.
SC instead requires the trajectory to enter every target region in a permitted order, independently of declarations and \Act{STOP}.
Thus SC separates physical visits from the model's reporting of those visits.
Appendix~\ref{app:tr-survey-details} gives the matching and trajectory-sampling rules.

\paragraph{Floor-plan quality and revision effects.}
\label{sec:tr-floorplan-metrics}
Let $P$ be the union of final valid free-space polygons and $T$ the full horizontal projection of the selected connected NavMesh region on the target floor, including unexplored regions.
Using continuous planar area $A(\cdot)$, we compute
\begin{equation}
\mathrm{Precision}=\frac{A(P\cap T)}{A(P)},\quad
\mathrm{Recall}=\frac{A(P\cap T)}{A(T)},\quad
\mathrm{IoU}=\frac{A(P\cap T)}{A(P\cup T)}.
\label{eq:tr-floorplan}
\end{equation}
The fixed start position and heading transform the map into evaluation coordinates without subsequent optimization of translation, rotation, or scale.
Localization errors therefore contribute to map error.
There is no separate success threshold, and recall does not distinguish unexplored regions from observed regions omitted from the map.

To evaluate a revision at decision $t$, we apply only replacements and deletions of existing polygons to the previous map $P_{t-1}$, obtaining $P_t^{\mathrm{old}}$ without newly added polygons.
Its immediate effect in percentage points is
\begin{equation}
\Delta\mathrm{IoU}_t=100\left[\mathrm{IoU}(P_t^{\mathrm{old}},T)-\mathrm{IoU}(P_{t-1},T)\right].
\label{eq:tr-revision}
\end{equation}
This measures the immediate effect of editing existing regions, not the cumulative contribution of revisions to the final map.
Appendix~\ref{app:tr-survey-details} specifies polygon edge cases and the separate aggregation used for revisions.

\paragraph{Aggregation.}
We compute metrics per run, first averaging stage success within each multistage navigation run.
For each model, subtask, and information condition, we give equal weight to all applicable scorable runs.
Scorable task failures remain in the denominator.
We exclude missing or invalid values from the corresponding mean, including those for successful walking or return runs without a valid reference path.
We average fixed-route conditions A, B, and C separately without weighting by scene area, route length, or POI count.
Mean floor-plan IoU is the arithmetic mean of run-level IoUs, computed independently of mean precision and recall.
We aggregate map-revision effects by scene as specified in Appendix~\ref{app:tr-survey-details}.

\section{Experiments}
\label{sec:tr-experiments}

\subsection{Experimental Setup}
\label{sec:tr-setup}
We evaluate \Chk{seven} general VLMs in the shared harness without navigation fine-tuning.
Table~\ref{tab:tr-model-settings} lists their configured identifiers and reasoning settings.
\begin{table}[htbp]
\centering
\caption{Configured model identifiers and reasoning settings for the seven-model comparison.}
\label{tab:tr-model-settings}
\small
\begin{tabular*}{\linewidth}{@{\extracolsep{\fill}}llc@{}}
\toprule
Model & Configured identifier & \shortstack{Reasoning\\setting} \\
\midrule
Qwen3.8 Flash & \texttt{qwen3.8-flash} & xhigh \\
DeepSeek V4.1 Flash & \texttt{deepseek-v4.1-flash-1017} & high \\
Claude Sonnet 5.5 & \texttt{claude-sonnet-5-5} & high \\
Claude Opus 5.5 & \texttt{claude-opus-5-5} & medium \\
GPT-6.1 Sol & \texttt{gpt-6.1-sol} & medium \\
GPT-6 Astra & \texttt{gpt-6-astra} & medium \\
Gemini 4 Argon & \texttt{gemini-4-argon} & medium \\
\bottomrule
\end{tabular*}
\end{table}

We use \emph{frontier VLMs} to refer to GPT-6 Astra, GPT-6.1 Sol, Gemini 4 Argon, and Claude Opus 5.5.
These models \Chk{were released no earlier than GPT-6 Astra} and exhibit stronger spatial understanding than the remaining \Chk{three} models.

\paragraph{Evaluation sets.}
Table~\ref{tab:tr-episode-scope} summarizes the episode and run scope across all twelve subtasks.
Because these subtasks draw overlapping subsets from the scene collection in Sec.~\ref{sec:tr-scenes}, their scene counts should not be summed into a benchmark-wide total.
Route Execution and the four arrival subtasks together contain \Chk{109} episodes across \Chk{12} scenes, with \Chk{763} scorable runs across the seven models.
\Sub{Shortest route} uses a separate \Chk{20}-episode set in four scenes.
In Grounded Search, \Sub{Description-guided} search covers four small indoor and outdoor scenes and \Sub{Requirement-guided} search adds four large outdoor scenes to those same four venues, with five episodes per scene in each subtask.

\begin{table}[htbp]
\centering
\caption{Evaluation scope for the seven-model comparison. The five walking-navigation subtasks are reported together, and fixed-route memory replays five routes across three input conditions. Scene counts overlap across subtasks; the dash indicates that the Shortest route run count is not reported.}
\label{tab:tr-episode-scope}
\small
\setlength{\tabcolsep}{4pt}
\renewcommand{\arraystretch}{1.12}
\begin{tabularx}{\linewidth}{@{}l>{\raggedright\arraybackslash}Xcc@{}}
\toprule
Subtask & Evaluation scope & \shortstack{Episodes /\\conditions} & \shortstack{Runs per\\model} \\
\midrule
\multicolumn{4}{@{}l}{\textit{Route Execution and Explicit-Goal Navigation}} \\
\shortstack[l]{\Sub{Instruction}, \Sub{Single}, \Sub{Image goal},\\\Sub{Ordered}, and \Sub{Round trip}} & 12 scenes & 109 & 109 \\
\Sub{Shortest route} & 4 scenes & 20 & --- \\
\midrule
\multicolumn{4}{@{}l}{\textit{Grounded Search}} \\
\Sub{Description-guided} & 4 scenes & 20 & 20 \\
\Sub{Requirement-guided} & 8 scenes & 40 & 40 \\
\midrule
\multicolumn{4}{@{}l}{\textit{Area Survey}} \\
\Sub{Free exploration} & 5 scenes, 6 floors & 6 & 6 \\
\Sub{Fixed-route memory} & 4 scenes, 5 floors & $5\times3$ & 15 replays \\
\Sub{Memory-guided revisit} & 4 scenes, 5 floors & 15 & 15 \\
\Sub{Floor plan} & 10 scenes & 10 & 10 \\
\bottomrule
\end{tabularx}
\end{table}

\paragraph{Run selection.}
In Grounded Search, all seven models are evaluated on the same episodes with a single run per model--episode pair.
For each scene--model pair in \Sub{Floor plan}, we select the first normally completed run that follows the protocol and yields a scorable map.
We report precision, recall, and IoU for the resulting ten maps per model.

\paragraph{Area Survey execution conditions.}
\Sub{Free exploration} covers six floors, whereas \Sub{Fixed-route memory} replays five reference trajectories independently under conditions A--C.
All models perform the same fifteen \Sub{Memory-guided revisit} episodes, five each for single-target, ordered, and unordered requests.
Each model starts from its own condition-C memory (Sec.~\ref{sec:tr-survey-construction}).
We score trajectories at a 5\,m NavMesh geodesic threshold using the arrival, stopping, and spatial-completion criteria in Sec.~\ref{sec:tr-revisit-metrics}.

Each \Sub{Free exploration} run has a configured execution budget.
We measure final coverage at termination and compute AUC@300 over a shared 300-decision horizon, extending coverage after normal termination as described in Sec.~\ref{sec:tr-coverage-metrics}.
\Sub{Floor plan} is evaluated on its separate ten-scene set under the 200-decision cap specified in Appendix~\ref{app:tr-survey-details}.

\paragraph{Resource scope.}
A broader experimental inventory spans \Chk{1{,}755} normally completed runs across \Chk{eight} models and \Chk{26} scenes, including task failures, with an estimated aggregate runtime of roughly \Chk{4{,}900} hours and about \Chk{3.508} billion recorded tokens.
These broader totals do not serve as the denominators of the seven-model result tables; Appendix~\ref{app:tr-resource-accounting} separates the recorded runtime lower bound from estimated overhead and defines the accounting scope.

\subsection{Overall Results}
\label{sec:tr-overall-results}
Tables~\ref{tab:tr-navigation-arrival-results}--\ref{tab:tr-fixed-route-results} summarize performance across all twelve subtasks, including fixed-route memory under each localization condition.
We compare models within each task and metric and report no aggregate ranking.
Scene sets, information access, execution budgets, and required outputs vary across subtasks.
Cross-task comparisons therefore describe observed differences in performance without isolating the effect of any one task requirement.

\paragraph{Navigation and search.}
Tables~\ref{tab:tr-navigation-arrival-results} and~\ref{tab:tr-navigation-multistage-route-results} report instructed-route progress, single-goal arrival, stage success in multistage tasks, and submitted-route validity.
Although Gemini 4 Argon and GPT-6 Astra both attain at least \Chk{83.33\%} SR on \Sub{Single} and \Sub{Image goal}, their valid route rates on the separate \Sub{Shortest route} set are \Chk{15.00\%} and \Chk{75.00\%}, respectively.
In Grounded Search (Table~\ref{tab:tr-search-results}), Gemini 4 Argon leads both subtasks in SR whereas GPT-6 Astra leads in CPSR.
Section~\ref{sec:tr-goal-execution} examines this gap between goal arrival and execution quality, and Sec.~\ref{sec:tr-routes} analyzes route submission.
\begin{table}[htbp]
\centering
\caption{Route Execution and single-goal arrival. Scores use a 0--100 scale. Bold marks the best score and underline the second best in each column.}
\label{tab:tr-navigation-arrival-results}
\footnotesize
\setlength{\tabcolsep}{3pt}
\renewcommand{\arraystretch}{1.15}
\begin{tabular*}{\linewidth}{@{\extracolsep{\fill}}l*{6}{r}@{}}
\toprule
& \multicolumn{2}{c}{\Sub{Instruction}} & \multicolumn{2}{c}{\Sub{Single}} & \multicolumn{2}{c}{\Sub{Image goal}} \\
\cmidrule(lr){2-3}\cmidrule(lr){4-5}\cmidrule(lr){6-7}
Model & $\mathrm{SR}_{\mathrm{ckp}}\uparrow$ & CPSR$\uparrow$ & SR$\uparrow$ & CPSR$\uparrow$ & SR$\uparrow$ & CPSR$\uparrow$ \\
\midrule
Qwen3.8 Flash & \Chk{26.17} & \Chk{19.02} & \Chk{14.29} & \Chk{9.52} & \Chk{13.33} & \Chk{10.66} \\
DeepSeek V4.1 Flash & \Chk{32.40} & \Chk{20.68} & \Chk{9.52} & \Chk{6.14} & \Chk{13.33} & \Chk{8.90} \\
Claude Sonnet 5.5 & \Chk{53.06} & \Chk{34.93} & \Chk{33.33} & \Chk{23.48} & \Chk{26.67} & \Chk{18.98} \\
\midrule
Claude Opus 5.5 & \Chk{69.15} & \Chk{45.92} & \underline{\Chk{76.19}} & \Chk{46.11} & \Chk{73.33} & \Chk{42.97} \\
GPT-6.1 Sol & \Chk{79.54} & \Chk{65.40} & \Chk{71.43} & \Chk{56.81} & \underline{\Chk{83.33}} & \underline{\Chk{66.40}} \\
GPT-6 Astra & \underline{\Chk{80.12}} & \textbf{\Chk{70.45}} & \textbf{\Chk{90.48}} & \textbf{\Chk{74.40}} & \underline{\Chk{83.33}} & \textbf{\Chk{66.50}} \\
Gemini 4 Argon & \textbf{\Chk{85.25}} & \underline{\Chk{67.35}} & \textbf{\Chk{90.48}} & \underline{\Chk{65.96}} & \textbf{\Chk{93.33}} & \Chk{62.63} \\
\bottomrule
\end{tabular*}
\end{table}
\begin{table}[htbp]
\centering
\caption{Multistage navigation and submitted routes. Ordered and Round trip SR average stage success; Shortest route SR measures valid submissions on a separate episode set. SPL and Return SPL ($\mathrm{R}_{\mathrm{spl}}$) use a 0--1 scale; other metrics use 0--100. Bold and underline mark the best and second-best scores.}
\label{tab:tr-navigation-multistage-route-results}
\footnotesize
\setlength{\tabcolsep}{3pt}
\renewcommand{\arraystretch}{1.15}
\begin{tabular*}{\linewidth}{@{\extracolsep{\fill}}l*{7}{r}@{}}
\toprule
& \multicolumn{2}{c}{\Sub{Ordered}} & \multicolumn{3}{c}{\Sub{Round trip}} & \multicolumn{2}{c}{\Sub{Shortest route}} \\
\cmidrule(lr){2-3}\cmidrule(lr){4-6}\cmidrule(lr){7-8}
Model & SR$\uparrow$ & CPSR$\uparrow$ & SR$\uparrow$ & $\mathrm{R}_{\mathrm{spl}}\uparrow$ & CPSR$\uparrow$ & SR$\uparrow$ & SPL$\uparrow$ \\
\midrule
Qwen3.8 Flash & \Chk{10.53} & \Chk{8.90} & \Chk{11.11} & \Chk{0.00} & \Chk{9.03} & \Chk{0.00} & \Chk{0.00} \\
DeepSeek V4.1 Flash & \Chk{5.26} & \Chk{2.05} & \Chk{16.67} & \Chk{0.06} & \Chk{10.91} & \Chk{0.00} & \Chk{0.00} \\
Claude Sonnet 5.5 & \Chk{36.84} & \Chk{23.09} & \Chk{50.00} & \Chk{0.26} & \Chk{32.77} & \Chk{0.00} & \Chk{0.00} \\
\midrule
Claude Opus 5.5 & \Chk{47.37} & \Chk{30.60} & \Chk{55.56} & \Chk{0.25} & \Chk{36.62} & \Chk{25.00} & \Chk{0.22} \\
GPT-6.1 Sol & \Chk{73.68} & \Chk{54.78} & \Chk{77.78} & \Chk{0.46} & \Chk{59.61} & \underline{\Chk{70.00}} & \underline{\Chk{0.64}} \\
GPT-6 Astra & \underline{\Chk{89.47}} & \textbf{\Chk{71.91}} & \underline{\Chk{91.67}} & \underline{\Chk{0.72}} & \textbf{\Chk{78.67}} & \textbf{\Chk{75.00}} & \textbf{\Chk{0.68}} \\
Gemini 4 Argon & \textbf{\Chk{100.00}} & \underline{\Chk{71.23}} & \textbf{\Chk{94.44}} & \textbf{\Chk{0.79}} & \underline{\Chk{64.33}} & \Chk{15.00} & \Chk{0.14} \\
\bottomrule
\end{tabular*}
\end{table}
\begin{table}[htbp]
\centering
\caption{Grounded Search. SPL uses a 0--1 scale and SR/CPSR use 0--100. Bold marks the best score and underline the second best in each column.}
\label{tab:tr-search-results}
\footnotesize
\setlength{\tabcolsep}{3pt}
\renewcommand{\arraystretch}{1.15}
\begin{tabular*}{\linewidth}{@{\extracolsep{\fill}}l*{5}{r}@{}}
\toprule
& \multicolumn{3}{c}{\Sub{Description-guided}} & \multicolumn{2}{c}{\Sub{Requirement-guided}} \\
\cmidrule(lr){2-4}\cmidrule(lr){5-6}
Model & SR$\uparrow$ & SPL$\uparrow$ & CPSR$\uparrow$ & SR$\uparrow$ & CPSR$\uparrow$ \\
\midrule
Qwen3.8 Flash & \Chk{10.00} & \Chk{0.06} & \Chk{9.83} & \Chk{32.50} & \Chk{30.06} \\
DeepSeek V4.1 Flash & \Chk{30.00} & \Chk{0.14} & \Chk{20.05} & \Chk{45.00} & \Chk{32.08} \\
Claude Sonnet 5.5 & \Chk{30.00} & \Chk{0.15} & \Chk{20.98} & \Chk{52.50} & \Chk{38.46} \\
\midrule
Claude Opus 5.5 & \Chk{60.00} & \Chk{0.29} & \Chk{38.67} & \Chk{60.00} & \Chk{44.73} \\
GPT-6.1 Sol & \Chk{75.00} & \Chk{0.42} & \Chk{62.08} & \Chk{65.00} & \Chk{57.52} \\
GPT-6 Astra & \underline{\Chk{85.00}} & \underline{\Chk{0.53}} & \textbf{\Chk{73.05}} & \underline{\Chk{75.00}} & \textbf{\Chk{67.73}} \\
Gemini 4 Argon & \textbf{\Chk{95.00}} & \textbf{\Chk{0.60}} & \underline{\Chk{71.53}} & \textbf{\Chk{77.50}} & \underline{\Chk{61.91}} \\
\bottomrule
\end{tabular*}
\end{table}

\paragraph{Exploration and spatial records.}
Table~\ref{tab:tr-survey-results} reports free exploration, memory-guided revisits, and floor-plan reconstruction on their respective episode sets.
GPT-6 Astra leads in final coverage and AUC@300, while Gemini 4 Argon leads in POI Recall@2\,m.
GPT-6 Astra also achieves the highest full-task revisit SR (\Chk{46.67\%}) and mean floor-plan IoU (\Chk{44.09\%}).
When exploration-path differences are removed in \Sub{Fixed-route memory} (Table~\ref{tab:tr-fixed-route-results}), Gemini 4 Argon achieves the highest POI recall across all three localization conditions.
Section~\ref{sec:tr-spatial-records} examines how exploration strategy, pose estimation, record maintenance, and visit-progress tracking relate to these outcomes.
\begin{table}[!htbp]
\centering
\caption{Free exploration, memory-guided revisit, and floor-plan results on their respective episode sets. All values are percentages. Cov.\ is final coverage, AUC@300 is mean coverage over a common 300-decision horizon, and R@$\tau$ is POI recall at tolerance $\tau$. Revisit SR measures full-task success and SC spatial completion. Bold and underline mark the best and second-best scores.}
\label{tab:tr-survey-results}
\footnotesize
\setlength{\tabcolsep}{3pt}
\renewcommand{\arraystretch}{1.15}
\begin{tabular*}{\linewidth}{@{\extracolsep{\fill}}l*{9}{r}@{}}
\toprule
& \multicolumn{4}{c}{\Sub{Free exploration}} & \multicolumn{2}{c}{\Sub{Revisit}} & \multicolumn{3}{c}{\Sub{Floor plan}} \\
\cmidrule(lr){2-5}\cmidrule(lr){6-7}\cmidrule(lr){8-10}
Model & Cov.$\uparrow$ & AUC@300$\uparrow$ & R@2\,m$\uparrow$ & R@5\,m$\uparrow$ & SR$\uparrow$ & SC$\uparrow$ & Prec.$\uparrow$ & Rec.$\uparrow$ & IoU$\uparrow$ \\
\midrule
Qwen3.8 Flash & \Chk{52.59} & \Chk{27.87} & \Chk{0.57} & \Chk{1.15} & \Chk{0.00} & \Chk{13.33} & \Chk{13.15} & \Chk{21.59} & \Chk{8.35} \\
DeepSeek V4.1 Flash & \Chk{51.62} & \Chk{40.78} & \Chk{8.12} & \Chk{14.12} & \Chk{33.33} & \textbf{\Chk{53.33}} & \Chk{9.75} & \Chk{31.23} & \Chk{7.26} \\
Claude Sonnet 5.5 & \Chk{58.42} & \Chk{42.37} & \Chk{6.85} & \Chk{10.08} & \Chk{20.00} & \Chk{26.67} & \Chk{30.77} & \Chk{19.10} & \Chk{11.43} \\
\midrule
Claude Opus 5.5 & \Chk{72.84} & \underline{\Chk{57.76}} & \Chk{25.58} & \Chk{44.63} & \Chk{33.33} & \Chk{33.33} & \Chk{36.81} & \underline{\Chk{48.80}} & \Chk{24.17} \\
GPT-6.1 Sol & \underline{\Chk{76.98}} & \Chk{48.58} & \Chk{13.43} & \Chk{35.46} & \Chk{33.33} & \underline{\Chk{40.00}} & \underline{\Chk{60.18}} & \Chk{43.17} & \underline{\Chk{33.44}} \\
GPT-6 Astra & \textbf{\Chk{85.51}} & \textbf{\Chk{59.01}} & \underline{\Chk{37.16}} & \textbf{\Chk{64.01}} & \textbf{\Chk{46.67}} & \textbf{\Chk{53.33}} & \textbf{\Chk{73.30}} & \textbf{\Chk{51.04}} & \textbf{\Chk{44.09}} \\
Gemini 4 Argon & \Chk{62.38} & \Chk{56.69} & \textbf{\Chk{42.99}} & \underline{\Chk{61.08}} & \underline{\Chk{40.00}} & \underline{\Chk{40.00}} & \Chk{33.71} & \Chk{43.30} & \Chk{22.30} \\
\bottomrule
\end{tabular*}
\end{table}
\begin{table}[!htbp]
\centering
\caption{Fixed-route POI recall (\%). Each condition averages the same five reference routes; A--C are defined in Table~\ref{tab:tr-localization-inputs}. Bold marks the highest recall in each column.}
\label{tab:tr-fixed-route-results}
\footnotesize
\setlength{\tabcolsep}{3pt}
\renewcommand{\arraystretch}{1.15}
\begin{tabular*}{\linewidth}{@{\extracolsep{\fill}}l*{6}{r}@{}}
\toprule
& \multicolumn{2}{c}{A} & \multicolumn{2}{c}{B} & \multicolumn{2}{c}{C} \\
\cmidrule(lr){2-3}\cmidrule(lr){4-5}\cmidrule(lr){6-7}
Model & R@\Chk{2}\,m$\uparrow$ & R@\Chk{5}\,m$\uparrow$ & R@\Chk{2}\,m$\uparrow$ & R@\Chk{5}\,m$\uparrow$ & R@\Chk{2}\,m$\uparrow$ & R@\Chk{5}\,m$\uparrow$ \\
\midrule
Qwen3.8 Flash & \Chk{0.83} & \Chk{2.21} & \Chk{2.21} & \Chk{6.48} & \Chk{31.70} & \Chk{52.91} \\
DeepSeek V4.1 Flash & \Chk{2.52} & \Chk{4.77} & \Chk{7.51} & \Chk{15.86} & \Chk{32.37} & \Chk{44.30} \\
Claude Sonnet 5.5 & \Chk{12.11} & \Chk{27.00} & \Chk{8.04} & \Chk{12.33} & \Chk{35.92} & \Chk{54.55} \\
\midrule
Claude Opus 5.5 & \Chk{22.60} & \Chk{45.12} & \Chk{22.03} & \Chk{37.70} & \Chk{36.41} & \Chk{56.70} \\
GPT-6.1 Sol & \Chk{17.79} & \Chk{38.99} & \Chk{16.55} & \Chk{31.85} & \Chk{32.83} & \Chk{57.74} \\
GPT-6 Astra & \Chk{38.57} & \Chk{60.96} & \Chk{29.13} & \Chk{52.45} & \Chk{39.69} & \Chk{68.60} \\
Gemini 4 Argon & \textbf{\Chk{45.39}} & \textbf{\Chk{70.28}} & \textbf{\Chk{53.40}} & \textbf{\Chk{71.78}} & \textbf{\Chk{64.02}} & \textbf{\Chk{75.69}} \\
\bottomrule
\end{tabular*}
\end{table}

\begin{figure}[!t]
\centering
\small
\includegraphics[width=\linewidth]{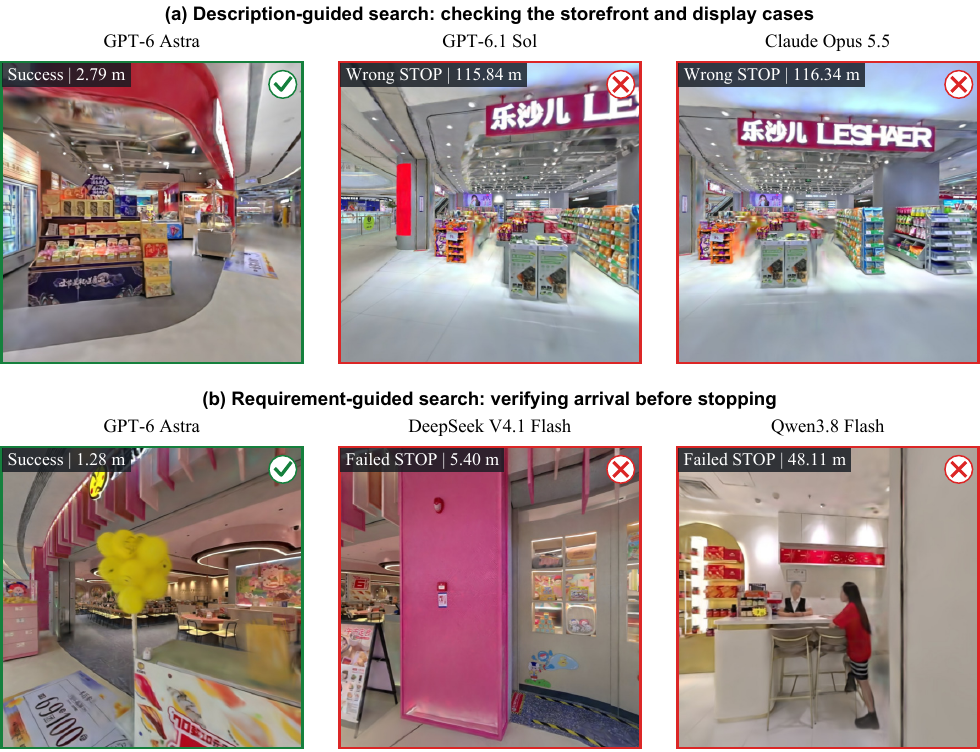}
\caption{Selected terminal views from Grounded Search cases. Panels retain the recorded outcomes and final target distances. (a) GPT-6 Astra confirms both the red entrance frame and the long glass display case, whereas GPT-6.1 Sol and Claude Opus 5.5 accept a similar storefront. (b) GPT-6 Astra stops successfully; DeepSeek V4.1 Flash identifies the restaurant but stops outside its arrival region, and Qwen3.8 Flash mistakes an unrelated counter for the target. Full trajectories and seven-model comparisons appear in Figures~\ref{fig:tr-description-cases}(a) and~\ref{fig:tr-requirement-cases}(a).}
\label{fig:tr-grounding-examples}
\end{figure}

\subsection{Goal Reaching and Execution}
\label{sec:tr-goal-execution}

\subsubsection{Long-Distance Arrival}
\label{sec:tr-long-distance-arrival}
\emph{Frontier VLMs already perform well on single-goal arrival; remaining failures mainly involve premature stopping near the goal or failure to recover from route deviations.}
Tables~\ref{tab:tr-navigation-arrival-results} and~\ref{tab:tr-search-results} show \Chk{three} performance tiers across \Sub{Single}, \Sub{Image goal}, and \Sub{Description-guided}.
Gemini 4 Argon and GPT-6 Astra reach at least \Chk{83.33\%} SR, Claude Opus 5.5 and GPT-6.1 Sol at least \Chk{60.00\%}, and Claude Sonnet 5.5 and the \Chk{two} flash models at most \Chk{33.33\%}.
In an \Sub{Image goal} episode in a parking lot, GPT-6 Astra issues \Act{STOP} after traversing about \Chk{213}\,m, still \Chk{8.2}\,m from the goal and outside the arrival radius.

In another episode, DeepSeek V4.1 Flash deviates from the route and fails to recover; it traverses about \Chk{470}\,m, \Chk{three} times the reference path length, and ends more than \Chk{240}\,m from the goal.
Most such failures involve a wrong turn at a junction.

\paragraph{Goal recognition and stopping.}
In the top row of Figure~\ref{fig:tr-image-goal-cases}, GPT-6 Astra checks the surrounding landmarks and issues \Act{STOP} 1.14\,m from the target.
GPT-6.1 Sol keeps adjusting its pose to match the reference views, although the task does not require matching the camera heading.
When the decision budget is exhausted, the run ends 3.65\,m from the target, within the arrival region.

\subsubsection{Grounding and Target Verification}
\label{sec:tr-grounding}
\paragraph{Named targets.}
Reaching the correct floor still leaves the task of identifying the storefront.
In the bottom row of Figure~\ref{fig:tr-single-cases}, GPT-6 Astra checks the target sign and stops 2.97\,m from the goal.
Claude Opus 5.5 mistakes another store on the same floor for the destination and stops 64.55\,m away.

\paragraph{Checking descriptive constraints.}
In Figure~\ref{fig:tr-grounding-examples}(a), GPT-6.1 Sol and Claude Opus 5.5 mistake open shelving for the described glass display cases and stop at a similar red storefront.
GPT-6 Astra continues searching and confirms the target after checking both the red entrance frame and the long glass display case.
This contrast demonstrates GPT-6 Astra's ability to integrate multiple visual cues for target discrimination.
GPT-6.1 Sol and Claude Opus 5.5 fail to reject a candidate that violates a key descriptive constraint.

Resolving visual ambiguity can also require active viewpoint changes.
In Figure~\ref{fig:tr-description-cases}(c), Claude Opus 5.5 accepts a similar coffee shop without confirming the inverted-triangle lights.
GPT-6.1 Sol approaches and turns toward the storefront to verify the white counter, black-framed sign, and inverted-triangle lights before stopping.

\paragraph{Verifying arrival after recognition.}
Even after recognizing a target from a distance, a model must decide how far to approach before stopping.
In Figure~\ref{fig:tr-grounding-examples}(b), GPT-6 Astra approaches incrementally and checks new observations before stopping successfully.
Qwen3.8 Flash instead associates a sushi restaurant's name on a directory with an unrelated counter.
DeepSeek V4.1 Flash identifies the correct restaurant but issues its final move and \Act{STOP} in the same decision.
It stops 5.40\,m away, just outside the 5\,m arrival region, without checking the view after the move.
GPT-6 Astra demonstrates closed-loop arrival control by using new observations to guide its final approach and stopping decision.

\paragraph{Preserving the requirement when changing destinations.}
In Figure~\ref{fig:tr-requirement-cases}(b), GPT-6 Astra encounters a blocked bridge on its way to a hotpot restaurant and reroutes to a noodle restaurant.
It checks the menu and seating to confirm that the alternative meets the user's request for a full meal.
GPT-6 Astra demonstrates the ability to replan while preserving the user's intent and verifying the replacement destination against the original requirement.
DeepSeek V4.1 Flash and Qwen3.8 Flash appear to rely on general dining cues without verifying that the alternative meets the user's requirement.
Both stop at a storefront outside the annotated qualifying set.
Additional cases in Appendix~\ref{app:tr-search-cases} examine whether models remember why they rejected a store and how they distinguish between store categories.

\subsubsection{Multi-Stage Completion}
\label{sec:tr-multistage}
\emph{Reaching a goal does not ensure a return to the start.}
\Sub{Ordered} and \Sub{Round trip} each require \Chk{two} stages: visiting \Chk{two} stores in order, or reaching a goal and returning to the start.
Table~\ref{tab:tr-navigation-multistage-route-results} shows that Gemini 4 Argon and GPT-6 Astra lead both subtasks with stage-averaged SRs of at least \Chk{89.47\%}.
Some other models often complete only \Chk{one} stage, which earns half credit in SR.
On \Sub{Round trip}, these runs receive \Chk{zero} Return SPL, which also weights successful round trips by return-path efficiency.
GPT-6.1 Sol reaches \Chk{77.78\%} SR and \Chk{0.46} Return SPL, compared with Return SPLs of \Chk{0.79} and \Chk{0.72} for the two leading models.
Claude Opus 5.5 and Claude Sonnet 5.5 reach \Chk{55.56\%} and \Chk{50.00\%} SR, with Return SPLs of \Chk{0.25} and \Chk{0.26}, respectively.
Qwen3.8 Flash completes no round trip: its Return SPL is \Chk{0.00}, and its \Chk{11.11\%} SR comes entirely from runs that complete a single stage.

\paragraph{Confirming goals before advancing.}
In Figure~\ref{fig:tr-ordered-cases}(a), Claude Opus 5.5 and GPT-6.1 Sol finish near the same location, but only Sol completes both stages.
Opus declares arrival 53.11\,m from the first target without clearly reading its sign, then reaches the second store.
Sol verifies and reaches both destinations in order.

\paragraph{Partial completion on the return stage.}
A model can earn credit for the return stage even if it misses the outbound goal.
In the middle row of Figure~\ref{fig:tr-round-trip-cases}, Qwen3.8 Flash declares arrival 27.32\,m short of the target, then returns to within 3.04\,m of the start.
It earns credit only for the return, while GPT-6 Astra completes both stages with a Return SPL of 0.92.

\subsubsection{Execution Quality and Path Efficiency}
\label{sec:tr-execution-quality}
\emph{The evaluated VLMs do not consistently achieve collision-free execution.}
In our harness, the models generate every primitive action without a low-level controller, and blocked moves occur even in successful runs.
Table~\ref{tab:tr-navigation-arrival-results} shows that every model's CPSR is below its checkpoint success rate on \Sub{Instruction} and its SR on \Sub{Single} and \Sub{Image goal}.
For example, Claude Opus 5.5 reaches \Chk{76.19\%} SR on \Sub{Single} but only \Chk{46.11} CPSR.
Gemini 4 Argon and GPT-6 Astra tie for the highest SR on \Sub{Single} at \Chk{90.48\%}, yet their CPSRs are \Chk{65.96} and \Chk{74.40}, respectively.
On \Sub{Image goal}, Gemini 4 Argon also leads in SR at \Chk{93.33\%}, but its CPSR of \Chk{62.63} is below GPT-6 Astra's \Chk{66.50} and GPT-6.1 Sol's \Chk{66.40}.
Table~\ref{tab:tr-search-results} shows the same ranking reversal in \Sub{Requirement-guided} search: Gemini 4 Argon leads SR at \Chk{77.50\%}, whereas GPT-6 Astra leads CPSR at \Chk{67.73}.

\paragraph{Checkpoint completion.}
Reaching the endpoint does not imply complete route execution.
In Figure~\ref{fig:tr-instruction-cases}(a), Gemini 4 Argon stops 2.80\,m from the goal but passes only the first 25 of 42 checkpoints consecutively.

\paragraph{Walking efficiency with a reference map.}
Because walking SPL weights arrival by trajectory length relative to the reference path, higher arrival rates can be offset by less direct routing.
In the \Sub{Image goal} subset with reference-map access in large single-floor scenes, Gemini 4 Argon attains higher SR than GPT-6 Astra (93.33\% versus 86.67\%) yet lower walking SPL (0.720 versus 0.751; Table~\ref{tab:tr-map-efficiency}).

\begin{table}[!htbp]
\centering
\caption{Arrival success and walking SPL in large single-floor scenes with a reference top-down map. All seven models use the same subsets: 12 \Sub{Single} episodes across four scenes and 15 \Sub{Image goal} episodes across five scenes per model. SR is expressed as a percentage, and SPL ranges from 0 to 1. All subset runs are included, with failures contributing zero.}
\label{tab:tr-map-efficiency}
\footnotesize
\setlength{\tabcolsep}{3pt}
\begin{tabular*}{\linewidth}{@{\extracolsep{\fill}}lrrrr@{}}
\toprule
& \multicolumn{2}{c}{\Sub{Single}} & \multicolumn{2}{c}{\Sub{Image goal}} \\
\cmidrule(lr){2-3}\cmidrule(l){4-5}
\textbf{Model} & SR (\%) & SPL & SR (\%) & SPL \\
\midrule
Qwen3.8 Flash & 25.00 & 0.211 & 6.67 & 0.056 \\
DeepSeek V4.1 Flash & 0.00 & 0.000 & 0.00 & 0.000 \\
Claude Sonnet 5.5 & 41.67 & 0.359 & 6.67 & 0.060 \\
Claude Opus 5.5 & 83.33 & 0.752 & 80.00 & 0.627 \\
GPT-6.1 Sol & 66.67 & 0.575 & 73.33 & 0.608 \\
GPT-6 Astra & 91.67 & 0.815 & 86.67 & 0.751 \\
Gemini 4 Argon & 83.33 & 0.691 & 93.33 & 0.720 \\
\bottomrule
\end{tabular*}
\end{table}

\begin{figure}[!t]
\centering
\includegraphics[width=\linewidth]{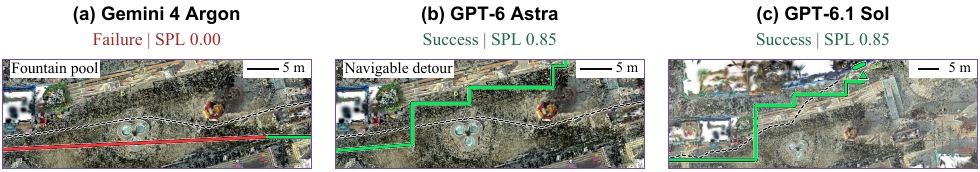}
\caption{\textbf{Selected submitted-route details.} Panels (a,b) compare routes at the fountain, and (c) shows GPT-6.1 Sol's revised final segment in another episode. Figure~\ref{fig:tr-submitted-route-cases} shows the full routes. Green lines trace submitted routes and black dashed lines trace shortest reference routes. In (a), red marks the segment through the fountain, identified as non-navigable by a separate geometric check. In (c), the triangle marks the route endpoint and the green bar marks the annotated target. Success labels and SPL values come from saved evaluation results.}
\label{fig:tr-route-examples}
\end{figure}

\subsection{Submitted-Route Construction}
\label{sec:tr-routes}
\emph{Leading in arrival does not ensure a valid returned route.}
In \Sub{Shortest route}, scoring depends on whether the model submits a valid route after exploration rather than on whether its exploratory path reaches the goal.
On this separate episode set (Sec.~\ref{sec:tr-setup}), GPT-6 Astra and GPT-6.1 Sol submit valid routes in \Chk{75.00\%} and \Chk{70.00\%} of episodes, respectively (Table~\ref{tab:tr-navigation-multistage-route-results}).
Claude Opus 5.5 achieves \Chk{25.00\%} and Gemini 4 Argon \Chk{15.00\%}.
The remaining \Chk{three} models submit no valid routes.
\par

\paragraph{Recording and applying traversability evidence.}
Without explicit instructions to do so, GPT-6 Astra and GPT-6.1 Sol record passable locations and obstacles using coordinates, whereas Gemini 4 Argon tracks its progress through landmarks.
In a scene with a fountain, GPT-6 Astra traverses a shortcut before including it in the submitted route, whereas Gemini 4 Argon submits a route through the fountain it navigated around during exploration.
The fountain comparison demonstrates GPT-6 Astra's ability to ground route construction in verified traversability, while Gemini 4 Argon fails to carry an observed obstacle constraint into its submitted route.
Figure~\ref{fig:tr-route-examples}(a,b) shows the submitted-route details around the fountain.

\paragraph{Revising a route after a blocked move.}
After a blocked move, GPT-6.1 Sol revises the final segment of its route, adding turns to detour around the obstruction and moving the endpoint to the entrance.
Figure~\ref{fig:tr-submitted-route-cases}(c) shows the revised route, with the final segment enlarged in Figure~\ref{fig:tr-route-examples}c.
The evaluator marks the submission as valid with an SPL of 0.85.
Appendix~\ref{app:tr-navigation-cases} compares all seven models.

\subsection{Exploration and Spatial Records}
\label{sec:tr-spatial-records}

\subsubsection{Exploration Coverage and Efficiency}
\label{sec:tr-exploration-results}
\emph{High final coverage does not imply efficient exploration.}
Whereas the preceding requests specify a goal, the \Sub{Free exploration} subtask of Area Survey specifies an area to survey, leaving the model to choose where to go and when to stop.
Table~\ref{tab:tr-survey-results} shows that GPT-6.1 Sol achieves higher final coverage than Claude Opus 5.5 but lower AUC@\Chk{300}.
Higher final coverage can also involve substantially more travel: in a traditional market, GPT-6.1 Sol traverses about \Chk{3{,}878}\,m to reach \Chk{86.80\%} final coverage, while GPT-6 Astra finishes at \Chk{84.41\%} after \Chk{1{,}676}\,m.
Low final coverage occurs both when models stop early and when they exhaust their decision budgets.
One Gemini 4 Argon run stops at decision \Chk{50} with \Chk{21.70\%} coverage, and Qwen3.8 Flash exhausts its budget in \Chk{five} runs while averaging only \Chk{52.59\%} final coverage across all its runs.

\paragraph{Coverage under common comparison budgets.}
At the shared 400\,m horizon, GPT-6 Astra achieves slightly higher coverage than Claude Opus 5.5 (54.71\% versus 53.61\% in Table~\ref{tab:tr-survey-exploration-budgets}).
Astra has a lower AUC over that distance (32.61\% versus 33.31\%).
Opus thus achieves higher average coverage over the 400\,m interval despite Astra's higher endpoint coverage.

\begin{table}[!htbp]
\centering
\captionsetup{font=footnotesize,skip=3pt}
\caption{\textbf{Free exploration.} Mean coverage and AUC (\%) over six scene floors at common comparison horizons (Sec.~\ref{sec:tr-coverage-metrics}). Final coverage is reported in Table~\ref{tab:tr-survey-results}. Bold marks maxima.}
\label{tab:tr-survey-exploration-budgets}
\footnotesize
\setlength{\tabcolsep}{2pt}
\begin{tabular*}{\linewidth}{@{\extracolsep{\fill}}lrrr@{}}
\toprule
\textbf{Model} & \shortstack{Coverage\\@300 decisions} & \shortstack{Coverage\\@400\,m} & \shortstack{AUC\\@400\,m} \\
\midrule
Qwen3.8 Flash & 45.59 & 31.43 & 21.30 \\
DeepSeek V4.1 Flash & 51.62 & 45.31 & 27.54 \\
Claude Sonnet 5.5 & 56.65 & 44.44 & 28.89 \\
Claude Opus 5.5 & 72.20 & 53.61 & \textbf{33.31} \\
GPT-6.1 Sol & 66.10 & 48.07 & 29.32 \\
GPT-6 Astra & \textbf{79.62} & \textbf{54.71} & 32.61 \\
Gemini 4 Argon & 62.38 & 54.43 & 32.75 \\
\bottomrule
\end{tabular*}
\end{table}

Appendix~\ref{app:tr-exploration-cases} examines how models verify pending branches before ending exploration.

\begin{figure}[!t]
\centering
\includegraphics[width=\textwidth]{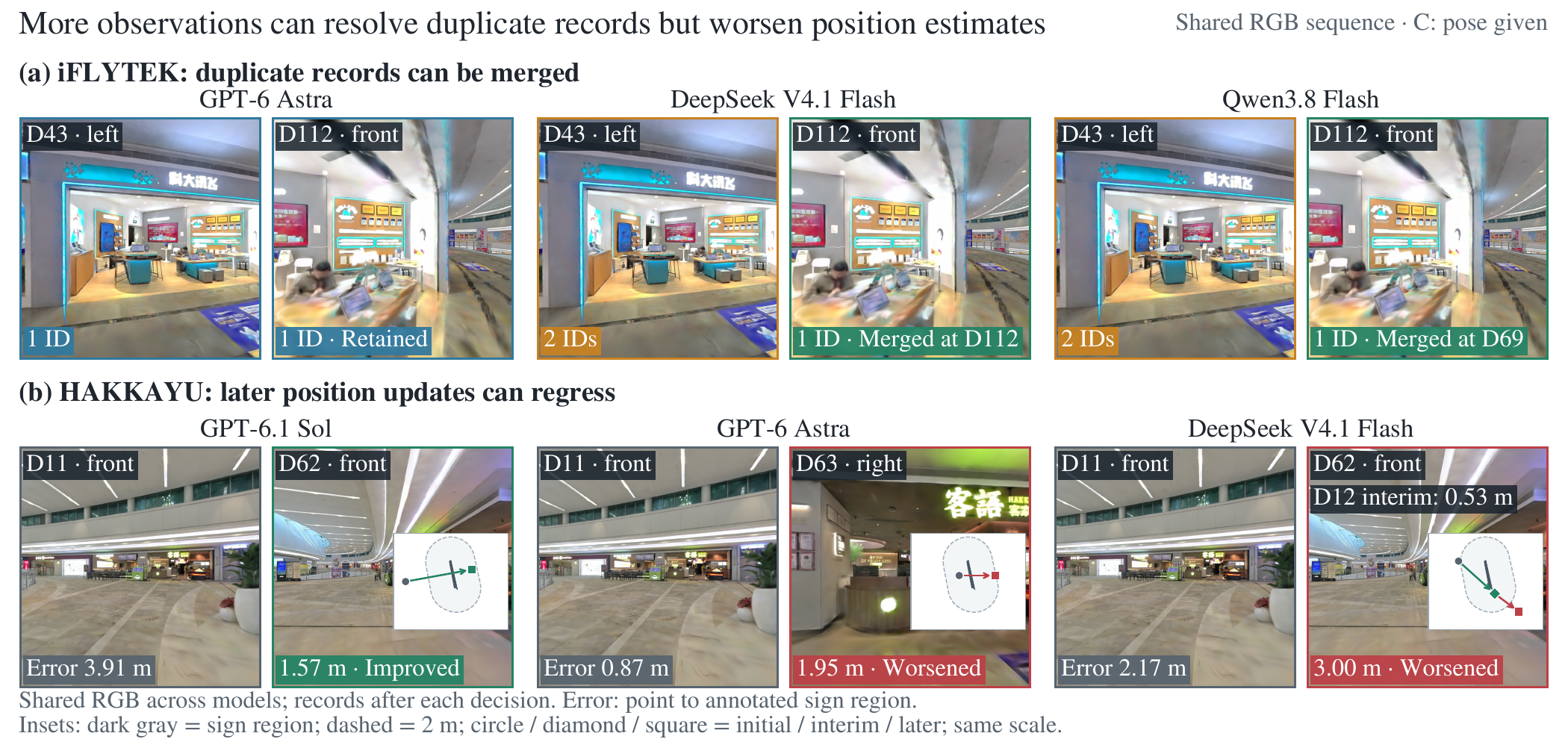}
\caption{\textbf{POI record updates under} \Sub{Fixed-route memory} \textbf{condition C.}
(a) DeepSeek V4.1 Flash and Qwen3.8 Flash merge duplicate POI records as replay proceeds.
(b) Later position estimates improve for GPT-6.1 Sol but deteriorate for GPT-6 Astra and DeepSeek V4.1 Flash.
Records are shown after each labeled decision.
Location error is measured to the annotated sign region; the insets share a scale. Decision indices (D) start at 1. RGB panels show actual model inputs; reference maps are used only for offline analysis.}
\label{fig:tr-survey-case-poi-updates}
\end{figure}

\subsubsection{Constructing and Retaining Records}
\label{sec:tr-record-construction}
\emph{Broad exploration does not ensure accurate POI inventories or floor plans.}
Table~\ref{tab:tr-survey-results} shows that GPT-6.1 Sol has higher coverage than Claude Opus 5.5 but lower POI Recall@\Chk{5}\,m.

\paragraph{Localization conditions.}
POI recall varies across the three localization conditions (Table~\ref{tab:tr-fixed-route-results}).
Four models have lower recall at both thresholds under condition B than under A.
Condition B adds structured execution feedback, but models still have to update position and heading numerically.
In one condition-B episode, GPT-6 Astra reverses the sign of a displacement, leaving a persistent position offset.
Such errors can affect recorded POI coordinates and may contribute to lower recall.

Condition C supplies the current ground-truth position and heading.
All seven models achieve higher recall at both thresholds under C than under B.
Claude Sonnet 5.5's Recall@5\,m falls from 27.00\% in A to 12.33\% in B, then rises to 54.55\% in C.
Gemini 4 Argon's recall increases steadily across A, B, and C (70.28\%, 71.78\%, and 75.69\%).
Localization is not the only source of error.
With ground-truth poses in condition C, Qwen3.8 Flash's Recall@\Chk{5}\,m rises from \Chk{6.48\%} in B to \Chk{52.91\%}, yet its Recall@\Chk{2}\,m reaches only \Chk{31.70\%}.

\paragraph{Floor-plan geometry.}
High POI recall does not guarantee accurate floor plans.
Gemini 4 Argon leads \Sub{Free exploration} in POI Recall@\Chk{2}\,m.
On the separate ten-scene floor-plan set, its \Chk{22.30\%} IoU trails GPT-6 Astra, GPT-6.1 Sol, and Claude Opus 5.5.
On the first floor of a shopping mall, Claude Opus 5.5's floor plan achieves \Chk{69.01\%} recall but only \Chk{27.50\%} precision.

\paragraph{Updating POI records.}
\label{sec:tr-poi-update-cases}
As observations accumulate, inventory updates can merge duplicates, corrupt earlier labels, or degrade location accuracy.
In one episode, GPT-6 Astra corrects a store name, replaces it with an incorrect name \Chk{two} decisions later, and retains the error despite unchanged coordinates.
Figure~\ref{fig:tr-survey-case-poi-updates} shows how records change during \Sub{Fixed-route memory} under condition C.
All models receive the same RGB frames and ground-truth camera poses (Sec.~\ref{sec:tr-information-protocols}).
DeepSeek V4.1 Flash and Qwen3.8 Flash merge duplicate entries for IFLYTEK as replay proceeds.
For HAKKAYU, later updates by GPT-6 Astra and DeepSeek V4.1 Flash move the estimated position farther from the annotated sign surface.
Even with ground-truth poses, revisions can reduce localization accuracy.

\begin{figure}[!t]
\centering
\includegraphics[width=\textwidth]{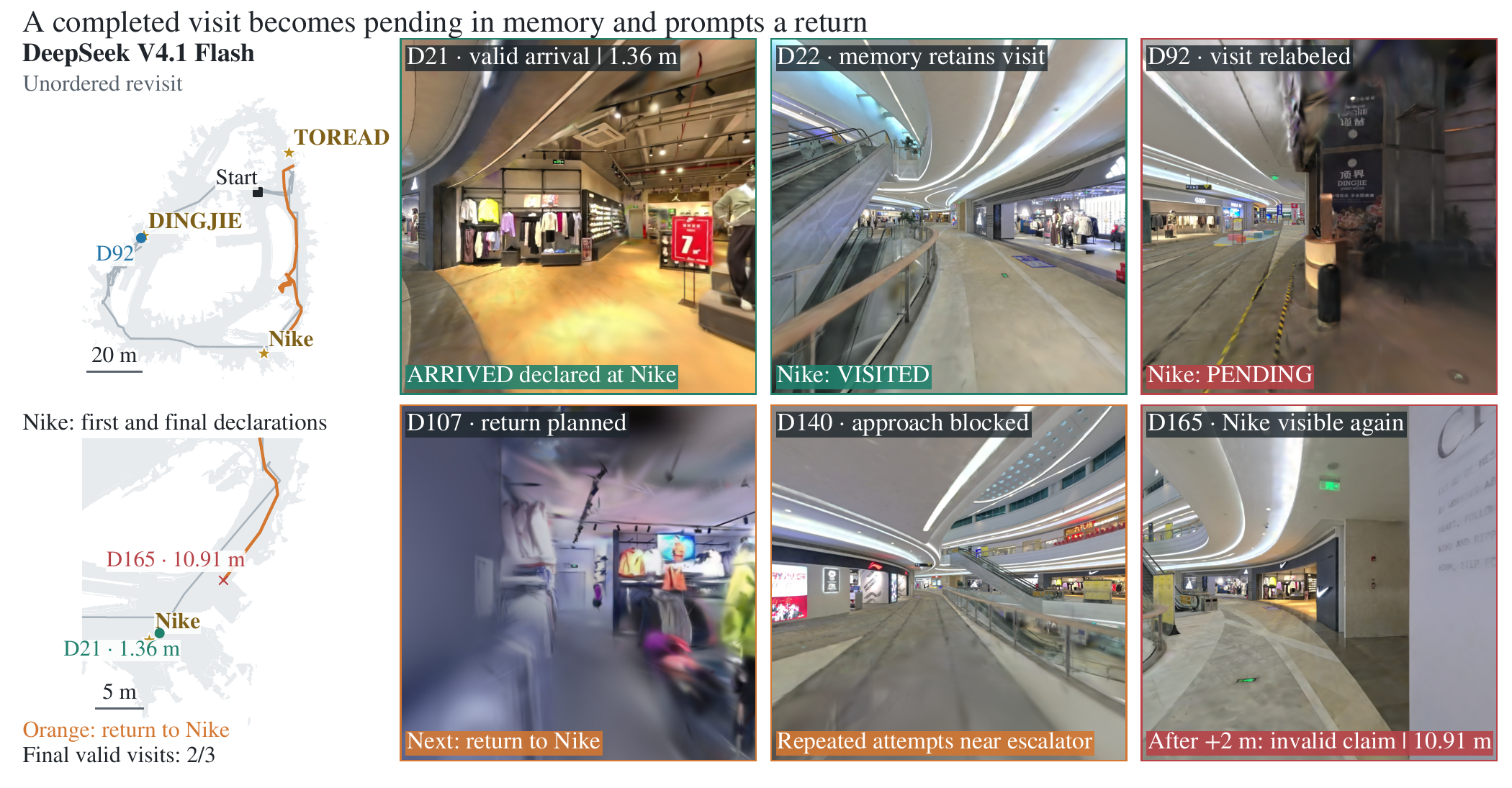}
\caption{\textbf{A completed visit becomes pending in memory.}
DeepSeek V4.1 Flash validly visits Nike, later marks it as pending, and returns along the orange trajectory segment.
The last declaration follows a further 2\,m translation after the displayed D165 input.
It remains 10.91\,m from Nike, and the run completes only two of three visits. Decision indices (D) start at 1. RGB panels show actual model inputs; reference maps are used only for offline analysis. Revisit distances are NavMesh geodesic distances to fixed POI anchors; outcomes use 5\,m scoring.}
\label{fig:tr-survey-case-visit-records}
\end{figure}

\subsubsection{Using and Revising Records}
\label{sec:tr-record-use}
\emph{Entering the target regions does not complete a revisit.}
\Sub{Memory-guided revisit} requires models to use their own POI inventories, confirm targets, and track task progress.
Table~\ref{tab:tr-survey-results} shows that DeepSeek V4.1 Flash enters every target region in a permitted order in \Chk{eight} episodes but fully completes only \Chk{five}.
GPT-6 Astra completes all \Chk{three} revisit variants in a traditional market.
In the single-target run, it checks the store sign, a refrigerated cabinet, and the neighboring store against its memory before declaring arrival.
Successful revisits also differ in cost: GPT-6 Astra and DeepSeek V4.1 Flash complete the same ordered revisit, traversing about \Chk{374}\,m and \Chk{640}\,m, respectively.

\paragraph{Completion across revisit types.}
Multi-target revisits require coordinating navigation with consistent tracking of completed and pending goals.
Six models reach a single-target SR of 0.6, but their multi-target results differ (Table~\ref{tab:tr-survey-revisit-types}).
GPT-6 Astra scores 0.6 on ordered revisits and 0.2 on unordered revisits.
Gemini 4 Argon scores 0.2 and 0.4, respectively.
On these episodes, completion rates are not consistently higher when models can choose the visit order.

On unordered revisits, DeepSeek V4.1 Flash enters all target regions in three of five episodes (SC of 0.6) but achieves an SR of only 0.2.
Full success also requires valid arrival declarations and a stop within the last accepted target's arrival region (Sec.~\ref{sec:tr-revisit-metrics}).

\begin{table}[!htbp]
\centering
\captionsetup{font=footnotesize,skip=3pt}
\caption{\textbf{Memory-guided revisit.} SR and SC on a 0--1 scale over five episodes per type and model, scored at 5\,m (Sec.~\ref{sec:tr-revisit-metrics}).}
\label{tab:tr-survey-revisit-types}
\footnotesize
\setlength{\tabcolsep}{2pt}
\begin{tabular*}{\linewidth}{@{\extracolsep{\fill}}lrrrrrr@{}}
\toprule
& \multicolumn{2}{c}{Single-target} & \multicolumn{2}{c}{Ordered} & \multicolumn{2}{c}{Unordered} \\
\cmidrule(lr){2-3}\cmidrule(lr){4-5}\cmidrule(l){6-7}
\textbf{Model} & SR & SC & SR & SC & SR & SC \\
\midrule
Qwen3.8 Flash & 0.0 & 0.2 & 0.0 & 0.2 & 0.0 & 0.0 \\
DeepSeek V4.1 Flash & 0.6 & 0.6 & 0.2 & 0.4 & 0.2 & 0.6 \\
Claude Sonnet 5.5 & 0.6 & 0.6 & 0.0 & 0.2 & 0.0 & 0.0 \\
Claude Opus 5.5 & 0.6 & 0.6 & 0.4 & 0.4 & 0.0 & 0.0 \\
GPT-6.1 Sol & 0.6 & 0.6 & 0.4 & 0.4 & 0.0 & 0.2 \\
GPT-6 Astra & 0.6 & 0.6 & 0.6 & 0.6 & 0.2 & 0.4 \\
Gemini 4 Argon & 0.6 & 0.6 & 0.2 & 0.2 & 0.4 & 0.4 \\
\bottomrule
\end{tabular*}
\end{table}

\FloatBarrier
\paragraph{Revising completed-visit records.}
\label{sec:tr-visit-record-cases}
Models can also overwrite valid completion records.
In the unordered shopping-mall revisit in Figure~\ref{fig:tr-survey-case-visit-records}, DeepSeek V4.1 Flash correctly declares arrival at Nike at D21, 1.36\,m from its anchor.
At D92 it marks Nike as pending again, and at D107 it plans a return trip.
When the storefront comes back into view, the model declares arrival again, this time 10.91\,m from the anchor and outside the 5\,m threshold.
The run ends with only two of the three targets validly visited.
The model returns unnecessarily to a completed target while another required visit remains incomplete.
Figure~\ref{fig:tr-survey-case-visit-records} and Appendix~\ref{app:tr-arrival-cases} illustrate two ways visit records can become inconsistent.
Models may log invalid arrivals as complete or mark completed visits as pending again.

\begin{figure}[!t]
\centering
\includegraphics[width=\textwidth]{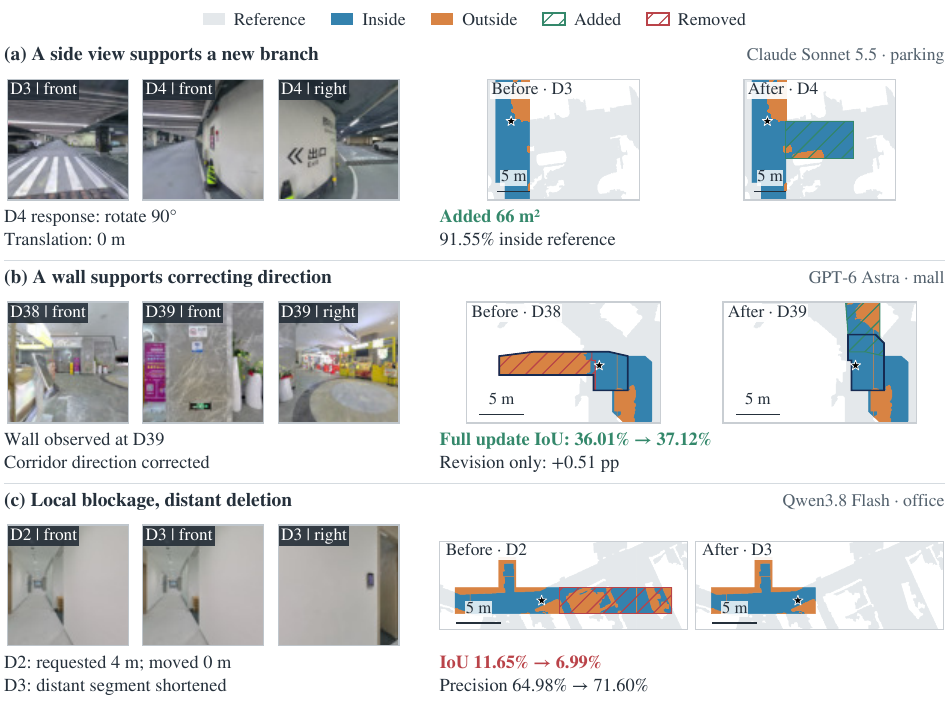}
\caption{\textbf{Observational evidence and map revisions.}
(a) A lateral view supports adding a branch.
(b) A nearby wall supports correcting a corridor's direction; the full update also adds a polygon, whereas the isolated replacement gains 0.51 percentage points of IoU.
(c) A local obstruction prompts removal of valid distant geometry.
Map pairs share coordinates and scale within each row and show local windows; scores use the full maps.
Stars mark observation poses. Decision indices (D) start at 1. RGB panels show actual model inputs; reference maps are used only for offline analysis.}
\label{fig:tr-survey-case-map-revisions}
\end{figure}

\paragraph{Effects of floor-plan revisions.}
Revisions can repair geometric errors or erase valid coverage.
More frequent edits do not necessarily yield larger immediate IoU gains (Table~\ref{tab:tr-survey-revisions}).
Qwen3.8 Flash edits existing polygons in 188 decisions, of which 71 improve IoU and 54 reduce it.
Its mean change across scenes is $-0.003$ percentage points.
Gemini 4 Argon edits existing regions in 111 decisions and averages $+0.347$ percentage points despite 40 edits that reduce IoU.
A few large losses can outweigh many small gains.
The mean also gives equal weight to each scene with revisions, regardless of the number of edits.
Table~\ref{tab:tr-survey-results} reports final map precision, recall, and IoU.

\FloatBarrier
\paragraph{Evidence for map revisions.}
\label{sec:tr-map-revision-cases}
Figure~\ref{fig:tr-survey-case-map-revisions} illustrates how the extent of a map edit can match or exceed the area supported by new observations.
In the parking lot, a side view supports the branch added by Claude Sonnet 5.5.
After seeing a wall up close on the mall's first floor, GPT-6 Astra realigns a corridor polygon.
IoU rises from 36.01\% to 36.52\% (+\Chk{0.51} percentage points) for this edit alone.
A new polygon raises it to 37.12\%, but Eq.~\eqref{eq:tr-revision} excludes additions.
In the office common area, a blocked move provides little evidence about a distant corridor.
Qwen3.8 Flash nevertheless shortens that corridor, removing valid mapped area.
Precision rises, but IoU falls from 11.65\% to 6.99\% ($-$\Chk{4.66} percentage points).
\par
\FloatBarrier

\section{Future Extensions}
\label{sec:tr-future-extensions}
We plan to extend \BenchName{} to tasks that require precise arrival for manipulation, use of a model's own floor plan, or multi-agent surveys of large venues.
\BenchName{} will support harnesses with different memory management strategies, tools, and low-level controllers.
We will compare specialized mobility models and compact on-device models with general VLMs in the same scenes.
We also plan repeated trials and evaluations in dynamic environments.

\section{Conclusion}
\label{sec:tr-conclusion}
We introduced \textbf{\BenchName{}} to evaluate how well general VLMs handle long-horizon mobility requests in diverse reconstructed environments.
We compared \Chk{seven} models on \Chk{12} subtasks ranging from following a prescribed route to independently surveying an area.

Without navigation fine-tuning, frontier VLMs can already reach distant goals and complete some multistage requests.
Gemini 4 Argon and GPT-6 Astra perform well on round trips, while several other models frequently complete only one stage.
In both Route Execution and Grounded Search, accounting for blocked moves lowers every model's score.

Similar arrival rates can mask differences in execution quality.
GPT-6 Astra and Gemini 4 Argon each reach the named store in \Chk{19} of \Chk{21} single-goal episodes, yet their collision-penalized success rates (CPSR) are \Chk{74.40} and \Chk{65.96}, respectively, on a 0--100 scale.
On a separate shortest-route task, Astra submits valid routes in \Chk{75\%} of episodes and Argon in \Chk{15\%}.
Validity requires a continuously traversable route from the start to the goal region. We score path efficiency separately.
In one courtyard, Argon walks around a fountain during exploration but submits a route straight through it.

Models produce incomplete POI inventories and floor plans.
For each revisit, the model starts a new episode with the text memory and POI inventory it built during a fixed-route replay.
Even GPT-6 Astra, the best model on memory-guided revisits, completes only \Chk{7} of \Chk{15} requests.

Autonomous long-horizon mobility will require models to execute routes reliably, maintain accurate spatial records over extended journeys, and use those records to guide subsequent decisions.
\BenchName{} provides a common testbed for measuring progress toward these capabilities.

\section{Contributions and Acknowledgments}
\label{sec:tr-contributions}
All authors listed below are affiliated with the ZYT AI Team.

\noindent
\begin{minipage}[t]{0.48\linewidth}
\textbf{Advisor}
\begin{itemize}[leftmargin=1.2em,topsep=4pt,itemsep=0pt,parsep=0pt]
\item Peiliang Li
\item Xiaozhi Chen
\end{itemize}

\medskip
\textbf{Project Leader}\par
\textit{Equal contribution.}
\begin{itemize}[leftmargin=1.2em,topsep=4pt,itemsep=0pt,parsep=0pt]
\item Weijie Fu
\item Chuangrong Chen
\item Jinghang Li
\end{itemize}
\end{minipage}\hfill
\begin{minipage}[t]{0.48\linewidth}
\textbf{Core Contributors}\par
\textit{Equal contribution.}
\begin{itemize}[leftmargin=1.2em,topsep=4pt,itemsep=0pt,parsep=0pt]
\item Jinghang Li
\item Yang Liu
\item Ziqi Gao
\item Zihan Huang
\item Dunbo Ning
\end{itemize}

\medskip
\textbf{Contributors}
\begin{itemize}[leftmargin=1.2em,topsep=4pt,itemsep=0pt,parsep=0pt]
\item Jintao Zhao
\item Xiangjun Deng
\item Gang Wang
\item Xuejiao Xu
\item Jiajin Su
\item Haiwei Kuang
\item Rong Tang
\item Haoqin Ji
\end{itemize}
\end{minipage}\par

\FloatBarrier
\phantomsection
\addcontentsline{toc}{section}{References}
\bibliographystyle{assets/plainnat}
\bibliography{references}

\FloatBarrier
\appendix
\section{Scene Categories and Atlas}
\label{app:tr-scene-atlas}
\begin{figure}[!ht]
\centering
\includegraphics[width=\textwidth,trim={0bp 605.52bp 0bp 0bp},clip]{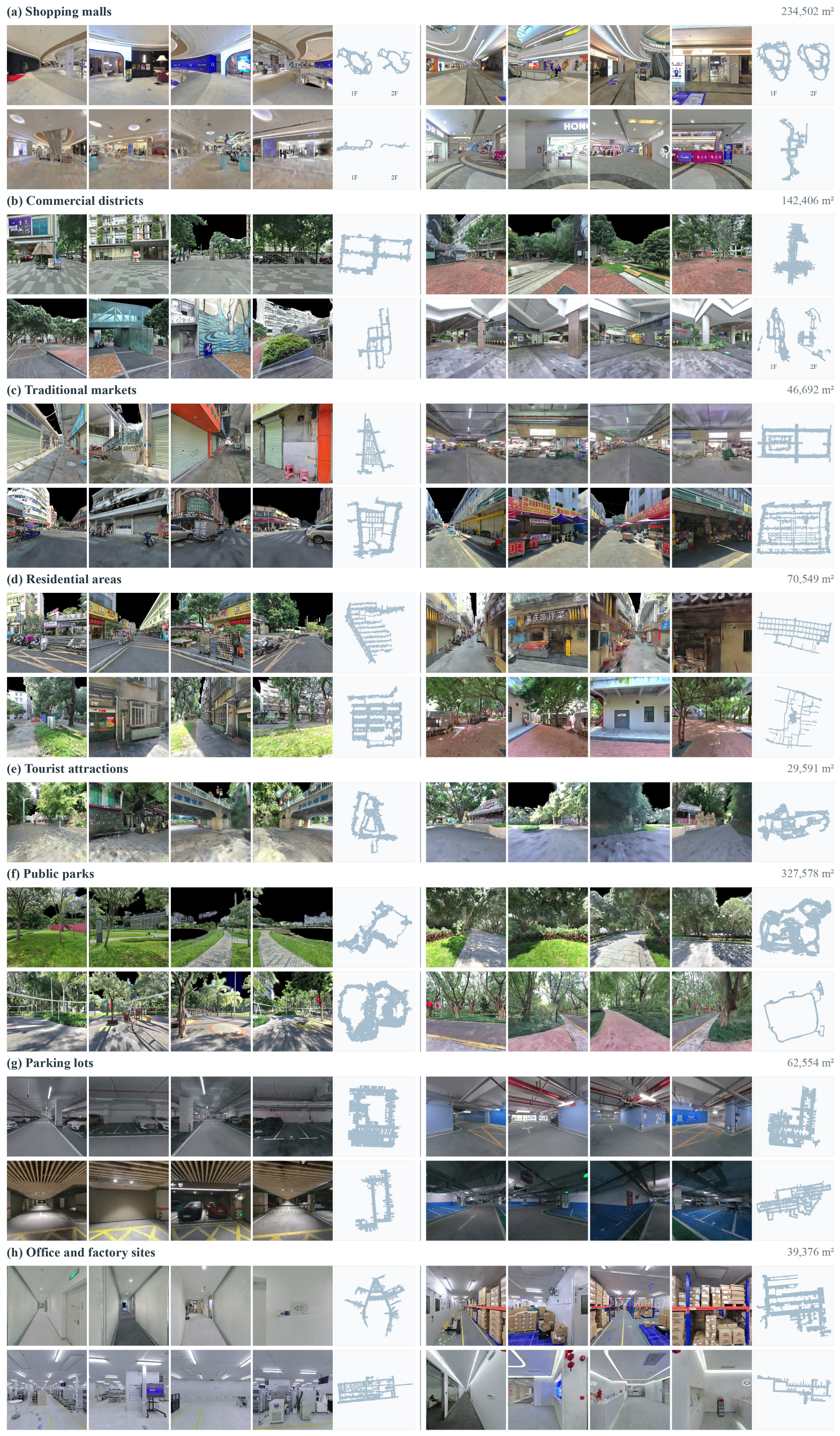}
\caption{\textbf{Venue categories (a--d).}
Each row shows two scenes, each with four egocentric views followed by its NavMesh.
Area labels give the category totals in Table~\ref{tab:tr-scene-statistics}.
Categories (e--h) continue on the following page.}
\label{fig:tr-venue-categories}
\end{figure}

Section~\ref{sec:tr-scenes} reports scene statistics, defines walkable area, and describes scene capture and annotation.
The eight venue categories differ in scale, floor layout, and store density.

\noindent\textbf{Shopping malls.}
Of the \Chk{31} shopping malls, \Chk{17} have multiple floors.
The median walkable area is \Chk{7{,}656}\,m$^2$ and the maximum is \Chk{22{,}393.37}\,m$^2$.
Stores and public facilities serve as both destinations and route landmarks.
Navigation between floors requires models to distinguish repeated corridor layouts and connect observations on either side of escalators and stairways.

\noindent\textbf{Commercial districts.}
Across \Chk{11} commercial districts (\Chk{two} multi-floor), walkable area has a median of \Chk{13{,}885}\,m$^2$ and reaches up to \Chk{24{,}977.34}\,m$^2$.
Storefronts distributed along open streets and pedestrian arcades support wider-area search, requiring models to separate actual entrances from adjacent signage when selecting qualifying destinations.

\noindent\textbf{Traditional markets.}
The \Chk{six} markets contain \Chk{479} annotated stores.
The median walkable area is \Chk{8{,}044}\,m$^2$ and the maximum is \Chk{9{,}851.82}\,m$^2$.
Stalls selling different goods support \Sub{Requirement-guided} search.
Models must distinguish and locate neighboring stalls despite closely spaced counters and signs.

\noindent\textbf{Residential areas.}
The \Chk{seven} residential-area scenes include stores that serve nearby residents.
Walkable area has a median of \Chk{8{,}956}\,m$^2$ and a maximum of \Chk{18{,}442.85}\,m$^2$.
Models must relate street-facing storefronts to internal pedestrian passages and retain store coordinates for later searches and revisits.

\begin{figure}[!t]
\ContinuedFloat
\centering
\includegraphics[width=\textwidth,trim={0bp 0bp 0bp 680.4bp},clip]{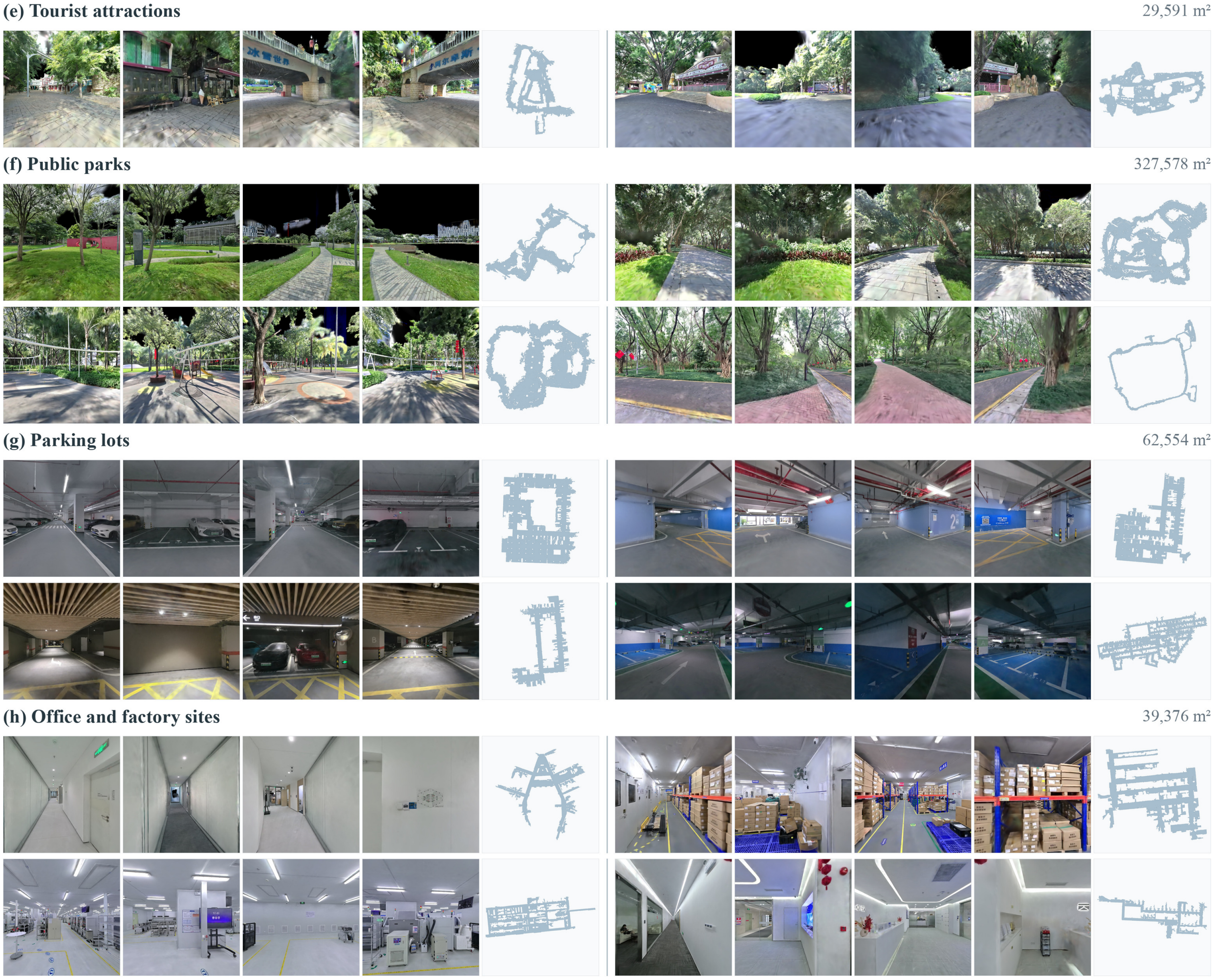}
\caption{\textbf{Venue categories (continued): (e--h).}
Each row shows two scenes, each with four egocentric views followed by its NavMesh.
Area labels give the category totals in Table~\ref{tab:tr-scene-statistics}.}
\end{figure}

\noindent\textbf{Tourist attractions.}
Covering \Chk{four} sites with \Chk{82} annotated stores, tourist attractions have a median walkable area of \Chk{7{,}549}\,m$^2$ and a maximum of \Chk{9{,}818.92}\,m$^2$.
Open walkways and visitor amenities extend navigation beyond indoor corridors, requiring models to relate landmarks over longer outdoor paths.

\noindent\textbf{Public parks.}
Public parks (\Chk{12} scenes) have the largest median walkable area among the \Chk{eight} categories at \Chk{28{,}862}\,m$^2$, reaching a maximum of \Chk{43{,}572.46}\,m$^2$.
Despite containing far fewer commercial stores, their broad walkable networks support long-range route following, image-goal navigation, and open-area exploration.

\noindent\textbf{Parking lots.}
Among the \Chk{eight} parking-lot scenes (\Chk{two} multi-floor), walkable area has a median of \Chk{5{,}754}\,m$^2$ and a maximum of \Chk{24{,}590.61}\,m$^2$.
Because annotated stores are sparse, these venues primarily support route following and image-goal navigation while testing traversability judgment across driving lanes and pillars.

\noindent\textbf{Office and factory sites.}
The \Chk{11} office and factory scenes have a median walkable area of \Chk{550}\,m$^2$ and a maximum of \Chk{17{,}461.98}\,m$^2$.
These workplaces extend route execution and floor-plan reconstruction to layouts with relatively few retail destinations.
Figure~\ref{fig:tr-venue-categories} shows examples from each category.
\FloatBarrier

\section{Detailed Construction and Evaluation Protocols}
\label{app:tr-protocols}
This appendix supplements the task definitions in Sec.~\ref{sec:tr-benchmark} and the evaluation framework in Sec.~\ref{sec:tr-evaluation} with construction constraints, interface parameters, and scoring edge cases.

\subsection{Shared Interface and Parameters}
\label{app:tr-harness-details}

\paragraph{Cameras and visual history.}
The front, left, and right cameras face $0^\circ$, $-90^\circ$, and $+90^\circ$ relative to the current heading.
Each camera is 1.3\,m above the ground and renders $1024\times1024$ images with a $90^\circ$ horizontal field of view.
The rolling history retains up to 11 earlier observation steps (12 steps including the current pose).
We sample along the executed trajectory at nominal intervals of 2\,m of translation or $45^\circ$ of rotation.
Regardless of age, historical front views have a resolution of $512\times512$ pixels and historical side views $362\times362$ pixels.

\paragraph{Response fields and action order.}
Each model response contains \Act{reasoning}, an ordered \Act{actions} list, and an optional \Act{memory} string.
In \Act{actions}, \Act{move(D)} translates along the current heading by $D$ meters (positive forward, negative backward).
\Act{rotate(A)} turns in place by $A$ degrees (positive rightward).
If issued, \Act{STOP} must come last.
If a translation becomes blocked, only the completed displacement is retained and all subsequent actions in that decision are skipped; task-specific arrival and termination rules follow below.

\paragraph{Memory and persistent records.}
Supplying a text-memory string replaces the prior memory in full, whereas omitting it leaves the saved text intact.
In \Sub{Free exploration}, \Sub{Fixed-route memory}, and \Sub{Memory-guided revisit}, the harness stores the POI inventory separately from text memory.
Models can add, revise, merge, or retract entries.
Unmentioned entries persist, and text compression leaves the inventory intact.
For exploration tasks with compression enabled, text exceeding \Chk{4{,}000} characters triggers a request to shorten it to \Chk{1{,}500} characters.
Compression does not consume navigation decisions but counts toward API requests, token usage, and runtime.

\paragraph{Tools.}
In eligible large single-floor scenes with reference-map access (Sec.~\ref{sec:tr-information-protocols}), requesting a map refresh returns an updated top-down map with a pose arrow indicating current position and heading, adding an API call without consuming a navigation decision.
Where elevator actions are enabled, requesting travel to a target floor occupies a dedicated decision.
This reference-map tool is distinct from inspecting a model's own submitted floor plan and is unavailable in \Sub{Instruction}, \Sub{Shortest route}, and Area Survey.

\subsection{Navigation Construction and Scoring Details}
\label{app:tr-navigation-details}

\paragraph{Sampling constraints.}
Scene scale uses the largest floor's walkable area, with the \Chk{5{,}500}\,m$^2$ boundary in Sec.~\ref{sec:tr-navigation-construction}.
Table~\ref{tab:tr-navigation-sampling} gives the minimum route distances and start clearances.
For small-scene arrival tasks, floor hints specify the goal floor relative to the starting floor or the preceding goal's floor, using levels derived from scene geometry.
\begin{table}[htbp]
\centering
\small
\caption{Distance and start constraints used to sample navigation episodes.}
\label{tab:tr-navigation-sampling}
\begin{tabularx}{\textwidth}{@{}>{\raggedright\arraybackslash}p{0.19\textwidth}Y>{\raggedright\arraybackslash}p{0.30\textwidth}@{}}
\toprule
\textbf{Tasks} & \textbf{Distance criterion} & \textbf{Start constraints} \\
\midrule
\Sub{Instruction} and the four arrival subtasks &
The first segment of the reference route must exceed 50\,m in small scenes or 150\,m in large single-floor scenes. \Sub{Ordered} and \Sub{Round trip} use the first stage. &
At least 1\,m from non-traversable boundaries. \\
\addlinespace
\Sub{Shortest route} &
The shortest NavMesh distance to the nearest acceptable goal region must be at least 50\,m in small scenes or 100\,m in large scenes. &
At least 1.5\,m from non-traversable boundaries; starts in the same scene and subtask must be at least 5\,m apart. \\
\bottomrule
\end{tabularx}
\end{table}

\paragraph{Decision budgets.}
Budgets count model decision rounds.
The base budget scales with the full reference-route length, summed across stages for multistage tasks.
We round up to an integer and enforce an 80-round minimum.
For \Sub{Shortest route}, we multiply this base budget by 1.5 and round up again.

\paragraph{Arrival declarations and forced endings.}
Single-goal arrival tasks evaluate the terminal position directly.
In \Sub{Ordered} and \Sub{Round trip}, we match the last two \Act{ARRIVED} declarations to the two stages in order.
A sole declaration applies to the first stage, and unmatched stages score zero.
We check each declaration against its target.
The final stage also requires stopping within that goal's arrival region.
The return path need not retrace the outbound trajectory.

A run may end when the budget runs out or the model returns a nonempty malformed response.
In either case, single-goal tasks still evaluate the terminal pose.
For multistage tasks, the scorer treats termination as a stop and appends an arrival declaration at the terminal pose before matching the last two declarations.
This synthetic declaration leaves the executed trajectory unchanged and does not carry over to Grounded Search or \Sub{Memory-guided revisit}, both of which require an explicit \Act{STOP}.

\paragraph{Checkpoints and endpoint arrival.}
An \Sub{Instruction} checkpoint has a \Chk{5}\,m acceptance radius.
A floor transition requires passing its entrance and exit in order.
Only the consecutive prefix before the first missed checkpoint contributes to Eq.~\eqref{eq:tr-checkpoint-sr}.
Endpoint arrival uses the named-POI conditions and is recorded separately as an auxiliary measure; reaching it does not recover skipped checkpoints.
The CPSR interval for this subtask ends at the last consecutively completed checkpoint, whereas arrival and search tasks use all executed decisions.

\paragraph{Route representation and validity.}
A \Sub{Shortest route} submission consists of 2--1024 points in meters on the horizontal world-$XZ$ plane, connected by straight segments.
Each update replaces the entire saved route, while omission preserves it.
Only the last effective submission is scored.
The route must start at the original position and remain continuously traversable along every segment.
Stairs and ramps are permitted, but wall crossings and jumps between floors invalidate the route.
The endpoint must lie within the named POI's \Chk{5}\,m arrival region in the target's traversable connected component.
The NavMesh reference distance between the endpoints must be finite.
Reaching the goal during exploration cannot substitute for a valid submission.
Traversability assumes a point-sized model and does not guarantee clearance for a finite-width robot.
We measure route length in three dimensions along the NavMesh surface, excluding exploratory travel.

\paragraph{Reference paths and unavailable values.}
The walking reference planner maintains at least 0.15\,m of obstacle clearance on the main route.
It favors wider passages within 1.20 times the native NavMesh shortest-path length.
If an endpoint falls below the clearance threshold, the planner allows a traversable terminal connector of at most 1\,m.
For Return SPL, the reference starts at the valid outbound arrival declaration matched during scoring and ends at the original start.
It is restricted to a corridor extending 10\,m to each side of the outbound trajectory, built separately on each floor, and uses the same clearance criterion with its length bound set by the actual outbound length.
The actual return length begins at that same matched declaration.
Scorable task failures (including single-stage completions in \Sub{Round trip}) receive zero, whereas successful walking or return runs lacking a valid reference path are omitted from that metric's mean.

\subsection{Grounded Search Details}
\label{app:tr-search-details}

\paragraph{Start and target sampling.}
Start poses lie on the NavMesh at least 1.5\,m from obstacle boundaries and at least 5\,m apart within each scene and subtask.
Bounded POI annotations define target regions independently of the camera poses used to render descriptions.
In \Sub{Description-guided} episodes, the shortest NavMesh path from the start to an acceptable target region must be at least 50\,m.
\Sub{Requirement-guided} episodes require at least 5\,m of horizontal clearance from the nearest qualifying region and a valid path to a qualifying store.
We resample candidates that fail visual, eligibility, or sampling checks without relaxing these thresholds.

\paragraph{Decision budgets and termination.}
We set the decision budget for each run based on the shortest NavMesh distance from the start to a qualifying target region, with a minimum of 80 decisions.
Neither search subtask requires intermediate \Act{ARRIVED} declarations.
A run ends when the model issues \Act{STOP} or exhausts its budget.
Runs without an explicit \Act{STOP} count as failures.

\paragraph{Target distance and SPL.}
Arrival distance is measured horizontally to the projected, bounded annotated surfaces of qualifying targets within the stopping pose's connected walkable component, rather than to description-camera poses or store-footprint approximations.
For \Sub{Description-guided} SPL, we sample candidate endpoints every 0.5\,m in the acceptable 5\,m target region.
The reference length is the shortest NavMesh distance from the original start to this region, and the evaluated length is the distance traveled.
Failed runs score zero.
A successful run scores one when both distances are zero.
We omit missing or invalid values from the corresponding mean and retain scorable failures in the denominator.

\subsection{Area Survey Details}
\label{app:tr-survey-details}

\paragraph{Replay and revisit budgets.}
Each normally completed \Sub{Fixed-route memory} run steps through the full prerecorded trajectory (115--500 rounds depending on the route), unaffected by proposed actions or \Act{STOP}.
Each \Sub{Memory-guided revisit} variant starts with its own copy of the model's condition-C memory and inventory.
Single-target episodes allow 150 decisions, and ordered or unordered episodes allow 300.
The travel limit is three times the reference path length through fixed POI anchors plus 20\,m.
A run ends on \Act{STOP}, exhaustion of either budget, or departure from the target floor.
In \Sub{Free exploration}, each run's configured execution budget remains distinct from the shared coverage-comparison horizons below.

\paragraph{Coverage discretization.}
Free-exploration coverage discretizes the target floor into 0.5\,m grid cells, marking a cell visible within a 10\,m radius and $270^\circ$ horizontal field of view when unobstructed under a 2D NavMesh line-of-sight check.
Initial poses, translations, and in-place rotations all contribute to the set of visible cells.
We count each cell once, and the initial view does not count as a decision.
We measure final coverage at termination.
We also evaluate endpoint coverage and the AUC means in Eq.~\eqref{eq:tr-coverage-auc} at shared horizons of $L\in\{200,400\}$\,m and $K\in\{100,300\}$ decisions.
If a run ends normally or exhausts its budget early, we hold its final coverage constant for the remaining interval and keep the denominator unchanged.

\paragraph{POI matching.}
Names are matched using fixed semantic-equivalence rules independently of coordinates.
Accepted variants include unambiguous abbreviations and brand names accompanied by category terms.
At each location threshold, the one-to-one assignment first maximizes the number of name-and-location matches, then minimizes their total location error.
Each record and annotated store can be matched at most once.
Records without coordinates receive no location credit, and a normally completed run with an empty inventory has zero recall.
The annotation scope is fixed within each subtask and includes unobserved stores in the denominator.

\paragraph{Revisit matching and trajectory checks.}
Ordered revisits accept a declaration only for the next required target.
Unordered revisits accept any remaining target.
Both ignore incorrect and duplicate declarations so that each goal counts at most once.
Full success requires valid declarations for every target followed by an explicit \Act{STOP} within the last accepted goal's arrival region.
The floor and travel-budget constraints also apply.
To evaluate spatial completion, we sample the executed trajectory at intervals of at most 0.10\,m and check entry into all target regions in a permitted order.
Normally completed task failures remain in the denominator with $S_i^{\mathrm{rev}}=0$ and retain their trajectory-based $Q_i$ values.

\paragraph{Map format and termination.}
Floor-plan polygons are specified in meters relative to the start pose ($+x$ along initial forward, $+y$ along initial left), with text memory capped at 2{,}000 characters.
Persistent polygon IDs support additions, replacements, and deletions.
A decision can add at most four new polygons; the map can contain at most 256 polygons and 8{,}192 vertices.
The harness rejects each invalid geometry with feedback and applies the valid edits.
Scoring uses the union of valid polygons in the final saved state.

Runs terminate upon full coverage under the online proxy, a third cumulative (not necessarily consecutive) \Act{STOP}, or 200 decisions.
Prior to full proxy coverage, a \Act{STOP} request may trigger a continuation prompt that discloses neither numeric coverage, reference geometry, nor uncovered areas; these stopping conditions impose no map-quality threshold.

\paragraph{Polygon scoring and revisions.}
We count overlapping regions once and exclude interior holes from the predicted area.
Out-of-bounds predictions remain in the precision and IoU denominators.
An empty map has undefined precision and zero recall and IoU.
We evaluate non-empty maps against the full target floor, including unexplored areas, using the fixed start transform without post-hoc alignment.

Any decision replacing or deleting existing polygons constitutes a single revision event evaluated jointly without newly added polygons (Eq.~\eqref{eq:tr-revision}), with $|\Delta\mathrm{IoU}|\leq 10^{-4}$ percentage points classified as near-unchanged.
We average $\Delta\mathrm{IoU}$ within each scene first and then average equally across scenes containing at least one revision, measuring immediate edit impact rather than cumulative contribution to the final map.

\subsection{Resource Accounting}
\label{app:tr-resource-accounting}
Resource totals cover \Chk{1{,}755} normally completed runs across \Chk{eight} models and \Chk{26} scenes, including task failures.
This broader inventory does not supply the denominators for the seven-model comparison tables.
Cumulative timers and request logs establish a recorded lower bound of \Chk{4{,}863.47} hours.
We estimate unrecorded overhead from request logs and runs matched by model and subtask.
Including this overhead gives roughly \Chk{4{,}900} hours of wall-clock time covering API response latency and environment stepping.
This estimate does not measure GPU compute time.
Recorded model-service usage totals roughly \Chk{3.508} billion tokens, with memory-compression calls contributing to API requests, token counts, and runtime despite consuming no navigation decisions.
\FloatBarrier

\section{Additional Results and Diagnostics}
\label{app:tr-diagnostics}

\subsection{Navigation Scores}
\label{app:tr-navigation-ns}
\begingroup
\setlength{\abovedisplayskip}{6pt plus 2pt minus 2pt}
\setlength{\belowdisplayskip}{6pt plus 2pt minus 2pt}
\setlength{\abovedisplayshortskip}{3pt plus 1pt minus 1pt}
\setlength{\belowdisplayshortskip}{3pt plus 1pt minus 1pt}
Goal distances and non-distance arrival conditions follow Sec.~\ref{sec:tr-arrival-metrics}; declaration matching and stopping rules are specified in Appendix~\ref{app:tr-navigation-details}.
The navigation score (NS) assigns partial credit according to goal proximity.
For goal distance $d$ in meters, define
\[
\phi(d)=\begin{cases}
1,&0\le d\le5,\\
(15-d)/10,&5<d<15,\\
0,&d\ge15.
\end{cases}
\]
At each evaluated position, the proximity score is $\phi(d)$ if all non-distance conditions for the corresponding goal hold, and zero otherwise.
Let $q_{ij}$ denote the resulting score for stage $j$.
We aggregate these scores as
\[
\mathrm{NS}=\frac{100}{M}\sum_{i=1}^{M}
\left(\frac{1}{n_i}\sum_{j=1}^{n_i}q_{ij}\right).
\]

Single-goal tasks use the terminal position.
Multistage tasks use the matched declaration positions, with the final stage taking the smaller score at the declaration and terminal positions:
\[
q_{i,n_i}=\min\!\left(q_{i,n_i}^{\mathrm{decl}},q_{i,n_i}^{\mathrm{end}}\right).
\]
The superscripts $\mathrm{decl}$ and $\mathrm{end}$ denote these two positions.
A missing matched declaration or failure to meet the final-stage stopping rule gives the affected stage a score of zero.
For \Sub{Instruction}, NS evaluates only the endpoint, with $n_i=1$, and is reported alongside checkpoint SR.

\par
\endgroup

\noindent\textbf{Goal proximity and checkpoint completion.}
Binary arrival scoring assigns zero both to runs that stop just outside the arrival threshold and to those that end far away.
NS distinguishes near-goal stops by awarding continuous proximity credit.
On \Sub{Image goal}, for example, GPT-6 Astra scores 83.33\% SR (Table~\ref{tab:tr-navigation-arrival-results}) and 93.54 NS (Table~\ref{tab:tr-navigation-ns}).
On \Sub{Instruction}, endpoint NS must be read alongside consecutive checkpoint completion.
Gemini 4 Argon satisfies the endpoint criteria in all 21 runs (100.00 endpoint NS) but completes every checkpoint in only 17.

\begin{table}[!htbp]
\centering
\caption{Navigation scores (NS). The seven models use the same 109 episodes across these five subtasks. Scores are computed from saved results according to Appendix~\ref{app:tr-navigation-ns} and range from 0 to 100. \Sub{Instruction} evaluates only the endpoint; the other subtasks evaluate their corresponding goal stages.}
\label{tab:tr-navigation-ns}
\footnotesize
\setlength{\tabcolsep}{2pt}
\begin{tabular*}{\linewidth}{@{\extracolsep{\fill}}lrrrrr@{}}
\toprule
\textbf{Model} & \shortstack{\Sub{Instruction}\\endpoint} & \Sub{Single} & \shortstack{\Sub{Image}\\\Sub{goal}} & \Sub{Ordered} & \shortstack{\Sub{Round}\\\Sub{trip}} \\
\midrule
Qwen3.8 Flash & 4.76 & 17.86 & 18.24 & 14.51 & 16.09 \\
DeepSeek V4.1 Flash & 19.05 & 9.52 & 13.33 & 5.26 & 19.72 \\
Claude Sonnet 5.5 & 23.73 & 41.41 & 29.17 & 39.32 & 59.22 \\
Claude Opus 5.5 & 73.55 & 85.27 & 74.46 & 48.65 & 58.57 \\
GPT-6.1 Sol & 90.48 & 82.81 & 89.69 & 73.68 & 82.30 \\
GPT-6 Astra & 90.48 & 90.48 & 93.54 & 92.10 & 96.21 \\
Gemini 4 Argon & 100.00 & 90.48 & 96.39 & 100.00 & 97.12 \\
\bottomrule
\end{tabular*}
\end{table}

\begin{table}[H]
\centering
\caption{Navigation scores for Grounded Search, using the same runs as the main results in Table~\ref{tab:tr-search-results}. Scores use a 0--100 scale; bold marks the highest score in each column.}
\label{tab:tr-search-ns}
\footnotesize
\setlength{\tabcolsep}{3pt}
\renewcommand{\arraystretch}{1.15}
\begin{tabular}{@{}lcc@{}}
\toprule
\textbf{Model} & \shortstack{\Sub{Description-guided}\\NS} & \shortstack{\Sub{Requirement-guided}\\NS} \\
\midrule
Qwen3.8 Flash & 10.00 & 42.81 \\
DeepSeek V4.1 Flash & 30.00 & 54.41 \\
Claude Sonnet 5.5 & 30.00 & 55.13 \\
Claude Opus 5.5 & 64.15 & 66.40 \\
GPT-6.1 Sol & 75.00 & 68.99 \\
GPT-6 Astra & 89.95 & 79.26 \\
Gemini 4 Argon & \textbf{95.00} & \textbf{79.95} \\
\bottomrule
\end{tabular}
\end{table}

\subsection{Grounded Search Scores}
\label{app:tr-search-ns}
The per-run proximity score is $\phi(d_i)$ from Appendix~\ref{app:tr-navigation-ns} when $g_i=1$, and zero otherwise.
The variables $g_i$ and $d_i$ follow the search arrival definition in Sec.~\ref{sec:tr-arrival-metrics}; metric aggregation follows Sec.~\ref{sec:tr-metrics}.

NS preserves the SR ranking in both search subtasks but changes the gaps between models (Tables~\ref{tab:tr-search-results} and~\ref{tab:tr-search-ns}).
In \Sub{Description-guided} search, GPT-6 Astra scores 85.00\% SR and 89.95 NS, while Gemini 4 Argon scores 95.00 on both measures.
Proximity credit thus narrows the gap from 10.00 percentage points to 5.05 points.
Claude Opus 5.5 also gains proximity credit (64.15 NS versus 60.00\% SR).
The other five models, including Argon, have identical SR and NS values.

In \Sub{Requirement-guided} search, proximity credit narrows one gap and widens another.
Claude Sonnet 5.5 (52.50\% SR) is 7.50 percentage points ahead of DeepSeek V4.1 Flash (45.00\%) and equally far behind Claude Opus 5.5 (60.00\%).
With proximity credit, Sonnet's lead over DeepSeek V4.1 Flash narrows to 0.72 NS points (55.13 versus 54.41).
Claude Opus 5.5 leads Sonnet by 11.27 points (66.40 versus 55.13).
Thus, the same margin in binary success can correspond to different gaps in NS when explicit near-target stops earn partial credit.

\begin{table}[H]
\centering
\captionsetup{font=footnotesize,skip=3pt}
\caption{\textbf{Floor-plan revisions.} Decision counts and scene-averaged $\Delta\mathrm{IoU}$ (pp) over ten scenes; see the scoring note below.}
\label{tab:tr-survey-revisions}
\footnotesize
\setlength{\tabcolsep}{2pt}
\begin{tabular*}{\linewidth}{@{\extracolsep{\fill}}lccr@{}}
\toprule
\textbf{Model} & Scenes & \shortstack{Improved / worsened /\\near-unchanged} & \shortstack{Mean $\Delta\mathrm{IoU}$\\(pp)} \\
\midrule
Qwen3.8 Flash & 10/10 & 71 / 54 / 63 & $-0.003$ \\
DeepSeek V4.1 Flash & 8/10 & 17 / 13 / 2 & $+0.035$ \\
Claude Sonnet 5.5 & 5/10 & 3 / 2 / 0 & $-0.595$ \\
Claude Opus 5.5 & 9/10 & 9 / 3 / 0 & $+0.269$ \\
GPT-6.1 Sol & 9/10 & 32 / 37 / 2 & $+0.007$ \\
GPT-6 Astra & 10/10 & 84 / 44 / 1 & $+0.253$ \\
Gemini 4 Argon & 9/10 & 66 / 40 / 5 & $+0.347$ \\
\bottomrule
\end{tabular*}
\par\smallskip
\begin{minipage}{\linewidth}
\footnotesize
\textit{Revision scoring.} The Scenes column counts scenes with revisions. Each decision that replaces or deletes existing regions counts once, with its edits evaluated jointly and additions excluded (Eq.~\eqref{eq:tr-revision}).
We first average $\Delta\mathrm{IoU}$ within each scene, then average equally over scenes with at least one revision; scenes without revisions do not contribute to this mean.
Changes with an absolute magnitude of at most $10^{-4}$ percentage points are classified as near-unchanged.
This statistic measures the immediate effect of editing existing regions, not the cumulative contribution of revisions to the final map.
\end{minipage}
\end{table}

\subsection{Map-Revision Diagnostics}
\label{app:tr-map-revisions}
Table~\ref{tab:tr-survey-revisions} reports complete revision counts and mean immediate effects; Sec.~\ref{sec:tr-record-use} discusses the model comparisons and cases.
The revision metric is defined in Eq.~\eqref{eq:tr-revision}.

\FloatBarrier

\section{Extended Case Studies}
\label{app:tr-cases}

\subsection{Navigation and Submitted Routes}
\label{app:tr-navigation-cases}

\begin{figure}[H]
\centering
\captionsetup{skip=4pt}
\includegraphics[width=\textwidth]{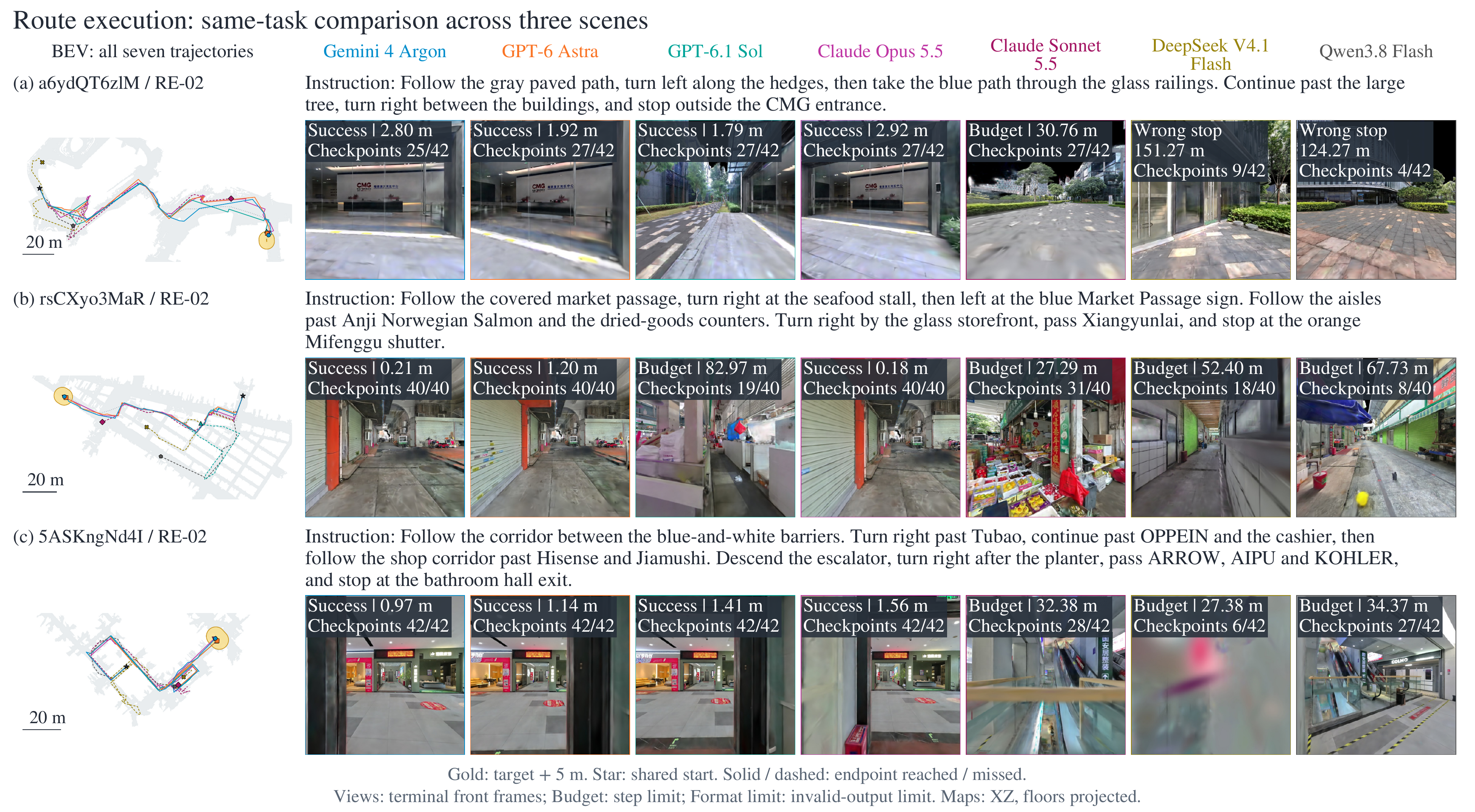}
\caption{\Sub{Instruction} \textbf{cases across seven models.} Each row shows one episode in a different scene. The left panel overlays the executed trajectories; the right panels show terminal front views. Labels report endpoint outcomes, final target distances, and completed route checkpoints under the \Chk{5}\,m evaluation. Endpoint success does not imply that every checkpoint was completed.}
\label{fig:tr-instruction-cases}
\end{figure}

\begin{figure}[H]
\centering
\captionsetup{skip=4pt}
\includegraphics[width=\textwidth]{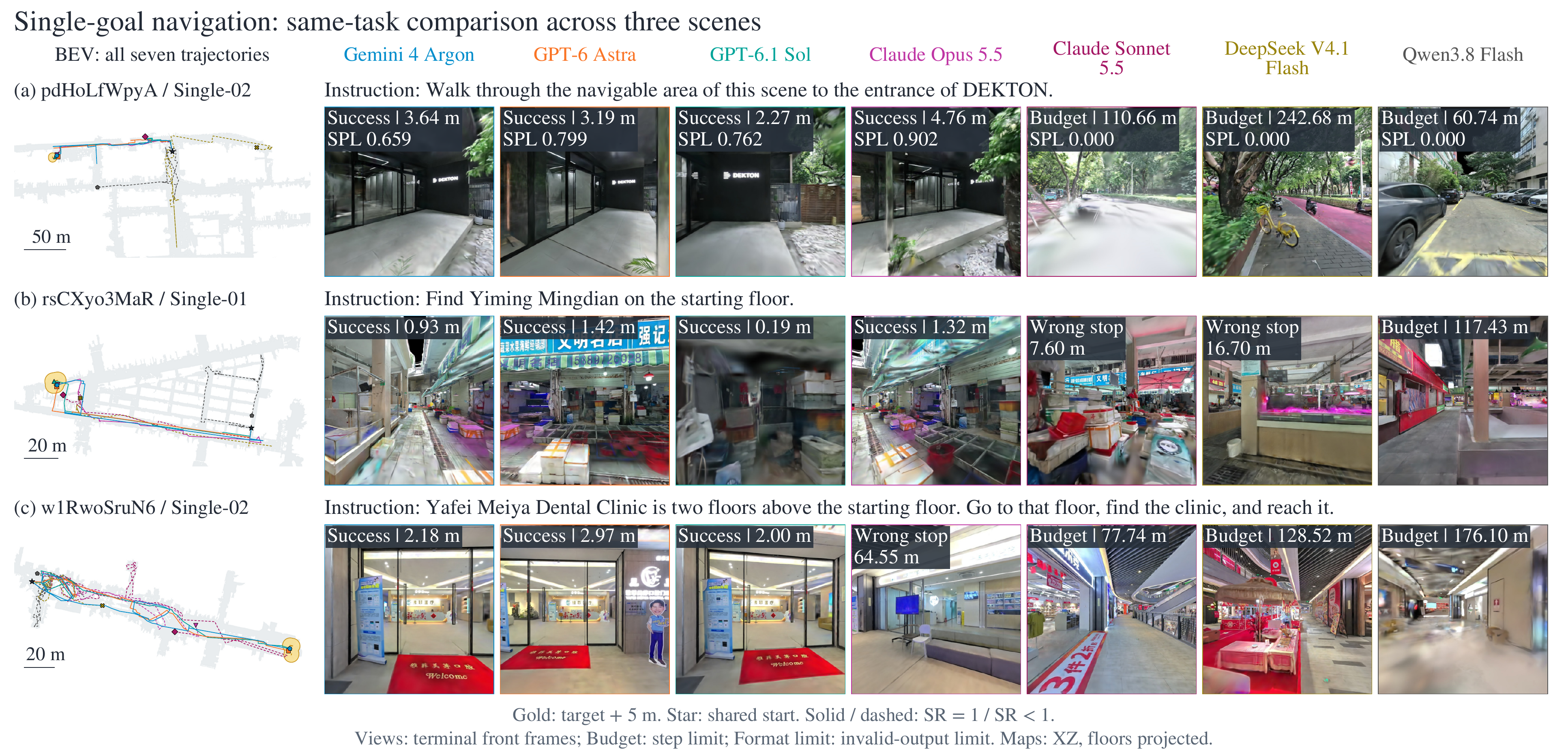}
\caption{\Sub{Single} \textbf{cases across seven models.} Each row compares one named target from the same starting pose across models. The left panel overlays the executed trajectories; terminal views show outcomes and final target distances. Outcomes and walking SPL use the \Chk{5}\,m arrival criterion; SPL is shown where applicable. The third row requires reaching a target two floors above the start.}
\label{fig:tr-single-cases}
\end{figure}

\begin{figure}[H]
\centering
\captionsetup{skip=4pt}
\includegraphics[width=\textwidth]{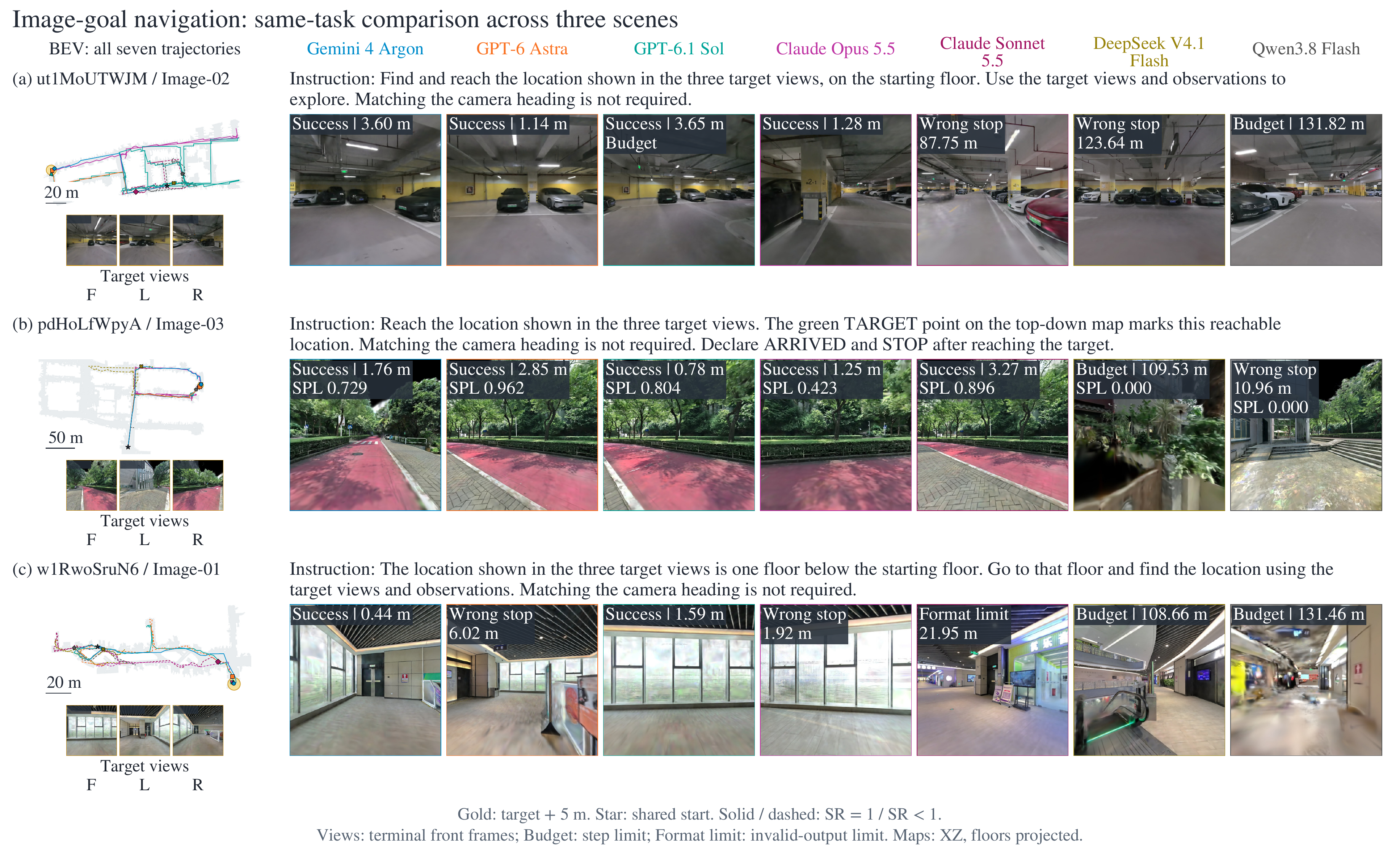}
\caption{\Sub{Image goal} \textbf{cases across seven models.} Each row uses the same target views and starting pose across models. The left panel overlays the executed trajectories and shows the three target views below the map. Terminal views report outcomes and target distances under the \Chk{5}\,m arrival criterion, with walking SPL where applicable. The second row is a large single-floor scene with a reference top-down map; the third requires reaching a target one floor below the start.}
\label{fig:tr-image-goal-cases}
\end{figure}

\begin{figure}[H]
\centering
\captionsetup{skip=4pt}
\includegraphics[width=\textwidth]{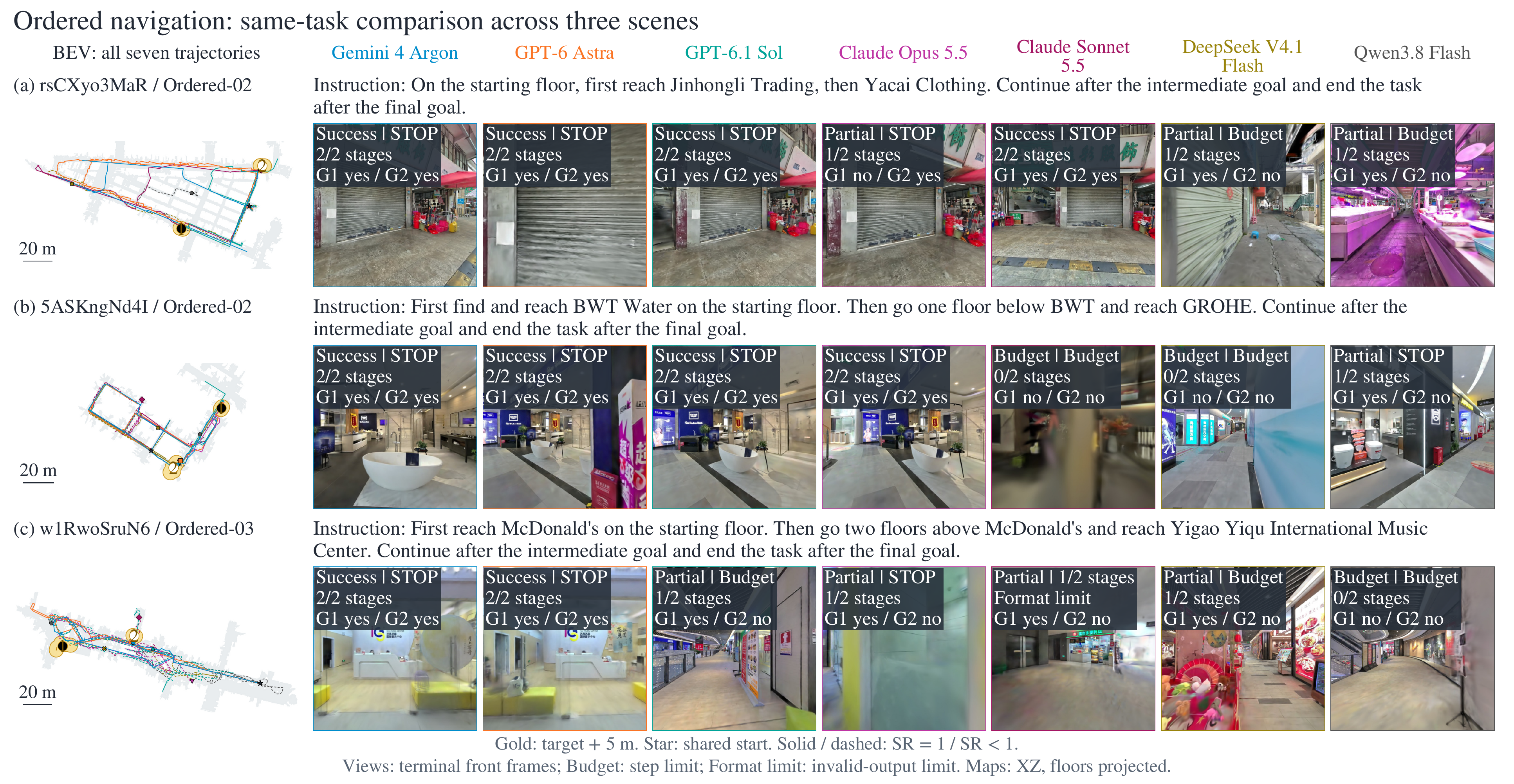}
\caption{\Sub{Ordered} \textbf{cases across seven models.} Each row requests two destinations in a stated order. The left panel overlays the executed trajectories; terminal views report the outcome for each stage. Both stages use the \Chk{5}\,m arrival criterion, with partial completion shown separately from full completion. The second and third rows require moving between floors.}
\label{fig:tr-ordered-cases}
\end{figure}

\begin{figure}[H]
\centering
\captionsetup{skip=4pt}
\includegraphics[width=\textwidth]{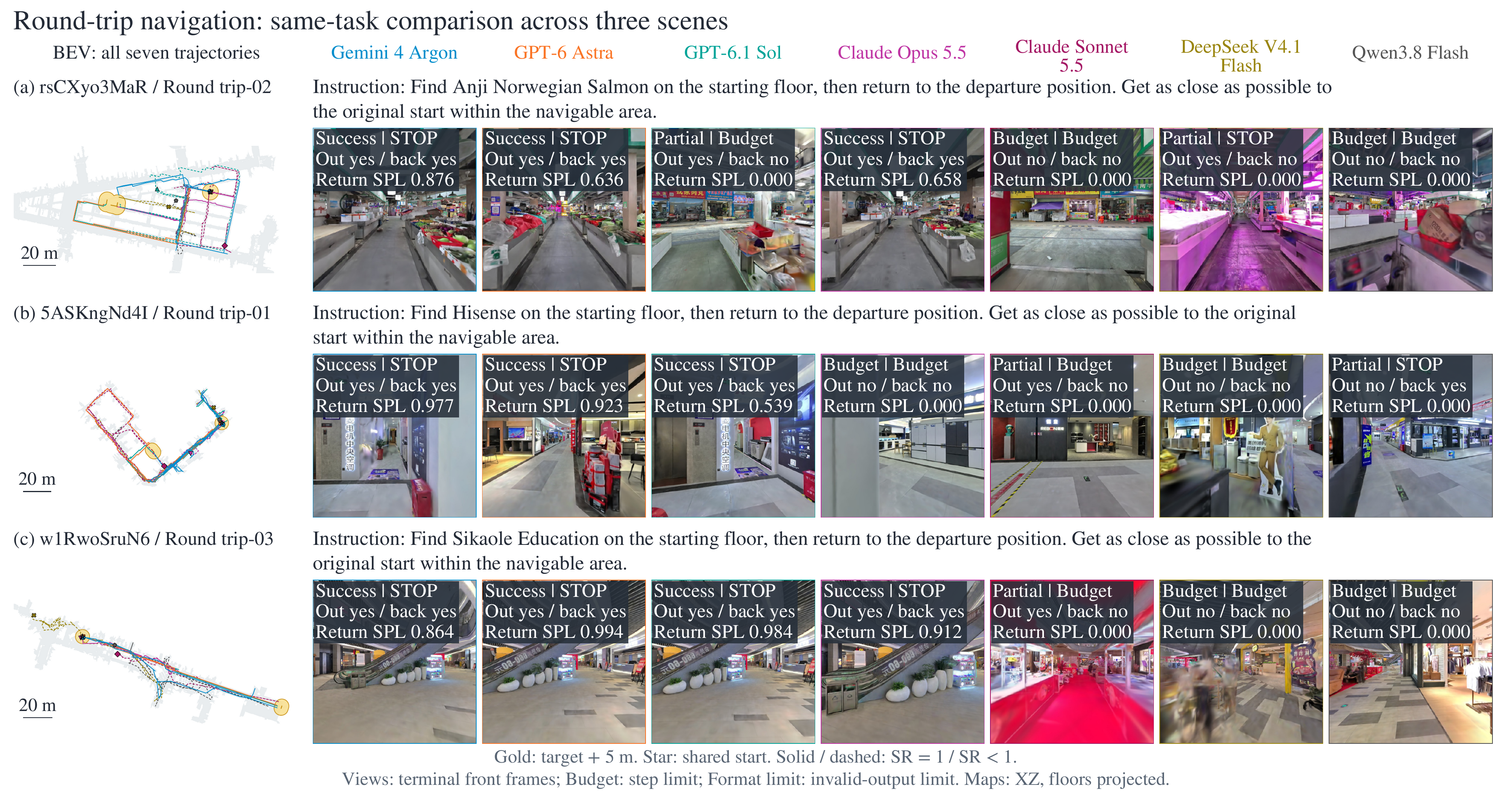}
\caption{\Sub{Round trip} \textbf{cases across seven models.} Each row asks models to reach a named destination and return to the shared start. The left panel overlays the executed trajectories; terminal views report outbound and return outcomes and Return SPL. Both stages use the \Chk{5}\,m arrival threshold, with the stage-specific conditions in Sec.~\ref{sec:tr-metrics}. The Return SPL reference route stays within 10\,m of the outbound trajectory on each floor. Return SPL is zero unless both stages succeed.}
\label{fig:tr-round-trip-cases}
\end{figure}

Figures~\ref{fig:tr-instruction-cases}--\ref{fig:tr-round-trip-cases} retain the complete seven-model comparisons for Route Execution and the four arrival subtasks.
Section~\ref{sec:tr-goal-execution} discusses selected cases of goal confirmation, stage completion, and route execution.

\begin{figure}[H]
\centering
\captionsetup{skip=4pt}
\includegraphics[width=\textwidth,trim={0bp 552bp 0bp 0bp},clip]{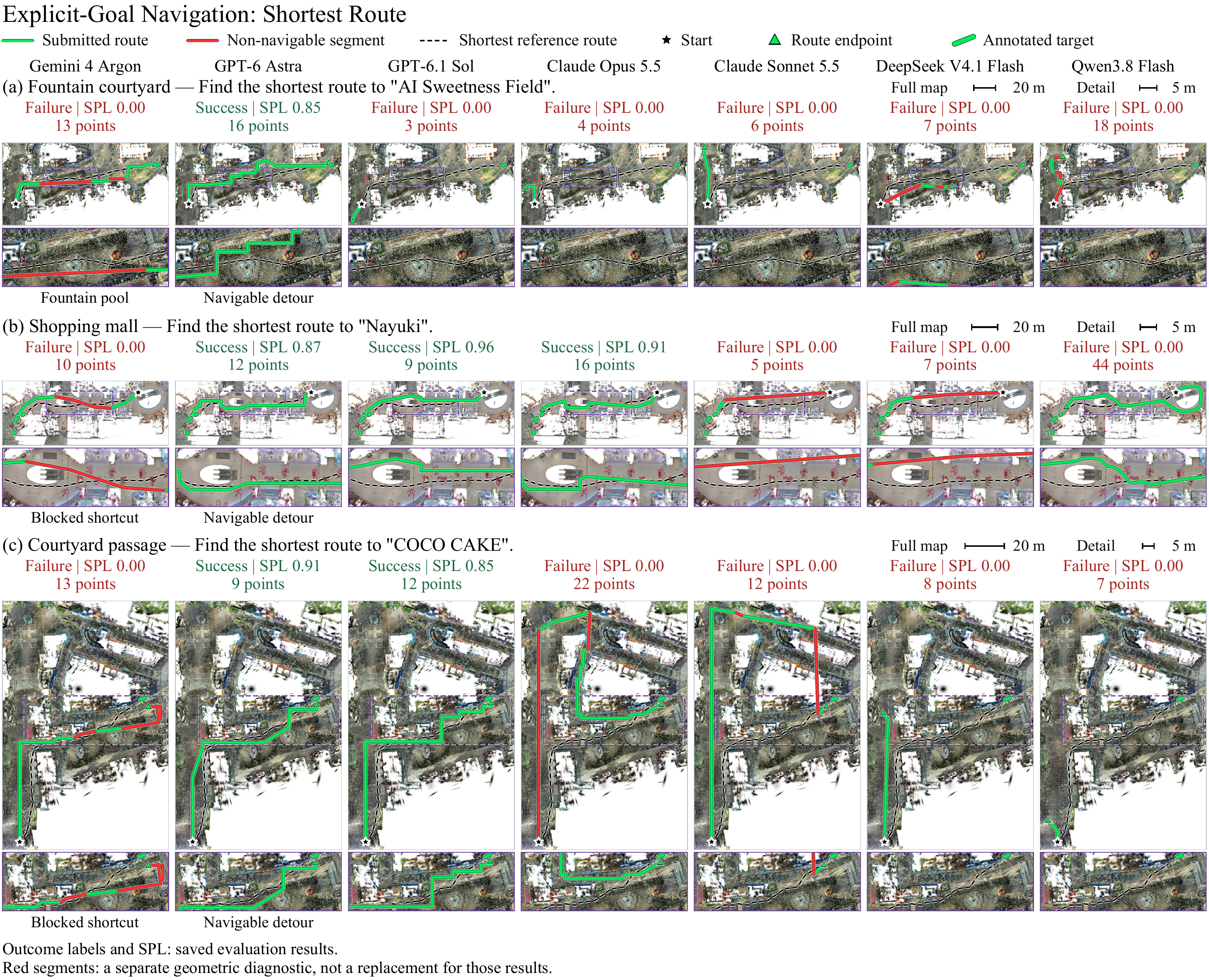}
\caption{\Sub{Shortest route} \textbf{submissions across seven models: (a,b).} Each row shares the same scene, instruction, start, and annotated target across models. Green lines trace submitted routes. A separate geometric check identifies non-navigable segments, shown in red. Black dashed lines trace shortest reference routes. Stars mark starts, green triangles mark route endpoints, and short green bars mark annotated targets. Purple boxes outline the regions enlarged below. Success labels and SPL values come from saved evaluation results.}
\label{fig:tr-submitted-route-cases}
\end{figure}

\begin{figure}[H]
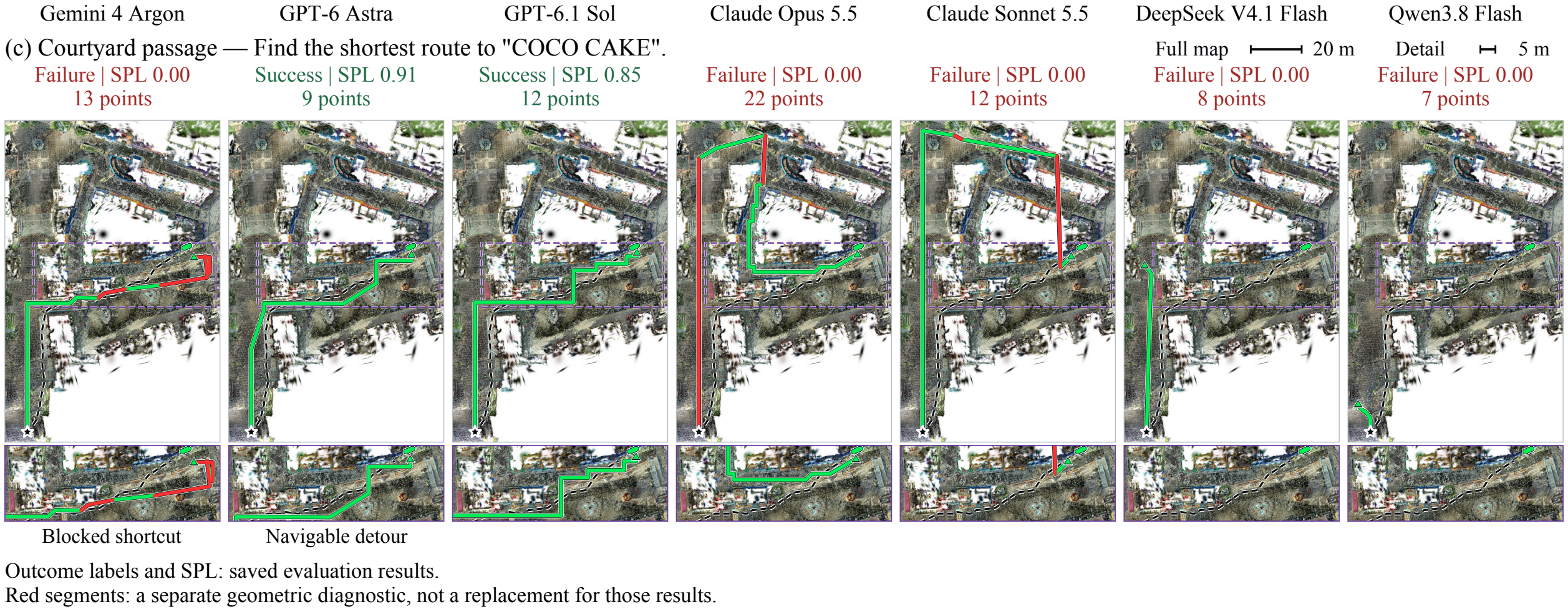

\ContinuedFloat
\centering
\captionsetup{skip=4pt}
\includegraphics[width=\textwidth,trim={0bp 1111bp 0bp 66bp},clip]{imgs/shortest_route_cases_tr.pdf}\par
\includegraphics[width=\textwidth,trim={0bp 0bp 0bp 652bp},clip]{imgs/shortest_route_cases_tr.pdf}
\caption{\Sub{Shortest route} \textbf{submissions across seven models (continued): (c).}
Model order, route conventions, and evaluation labels follow panels (a,b).}
\end{figure}

Figure~\ref{fig:tr-submitted-route-cases} shows complete \Sub{Shortest route} submissions for three episodes across seven models.
Section~\ref{sec:tr-routes} discusses the fountain comparison in panel (a) and GPT-6.1 Sol's route revision in panel (c).

\subsection{Grounded Search}
\label{app:tr-search-cases}
\begin{figure}[H]
\centering
\captionsetup{skip=4pt}
\includegraphics[width=\textwidth]{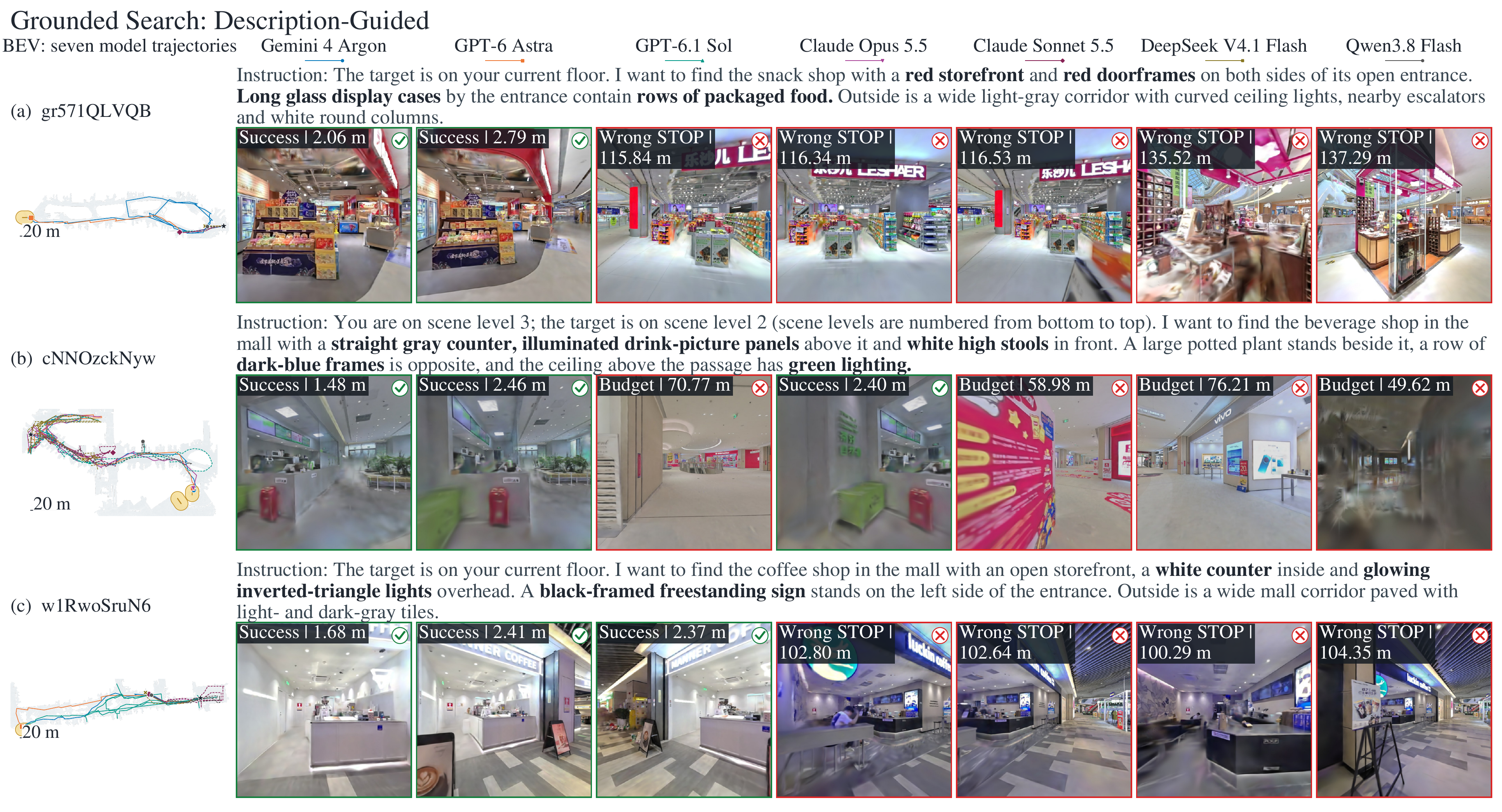}
\caption{\Sub{Description-guided} \textbf{search across seven models.} Each row shows a shared episode, with trajectories on the left and terminal views on the right. Stars mark shared starts; gold marks target surfaces and their 5\,m regions. Solid trajectories and green frames indicate success; dashed trajectories and red frames indicate failure. Labels report final target distances, and Budget denotes budget exhaustion.}
\label{fig:tr-description-cases}
\end{figure}

\begin{figure}[H]
\centering
\captionsetup{skip=4pt}
\includegraphics[width=\textwidth]{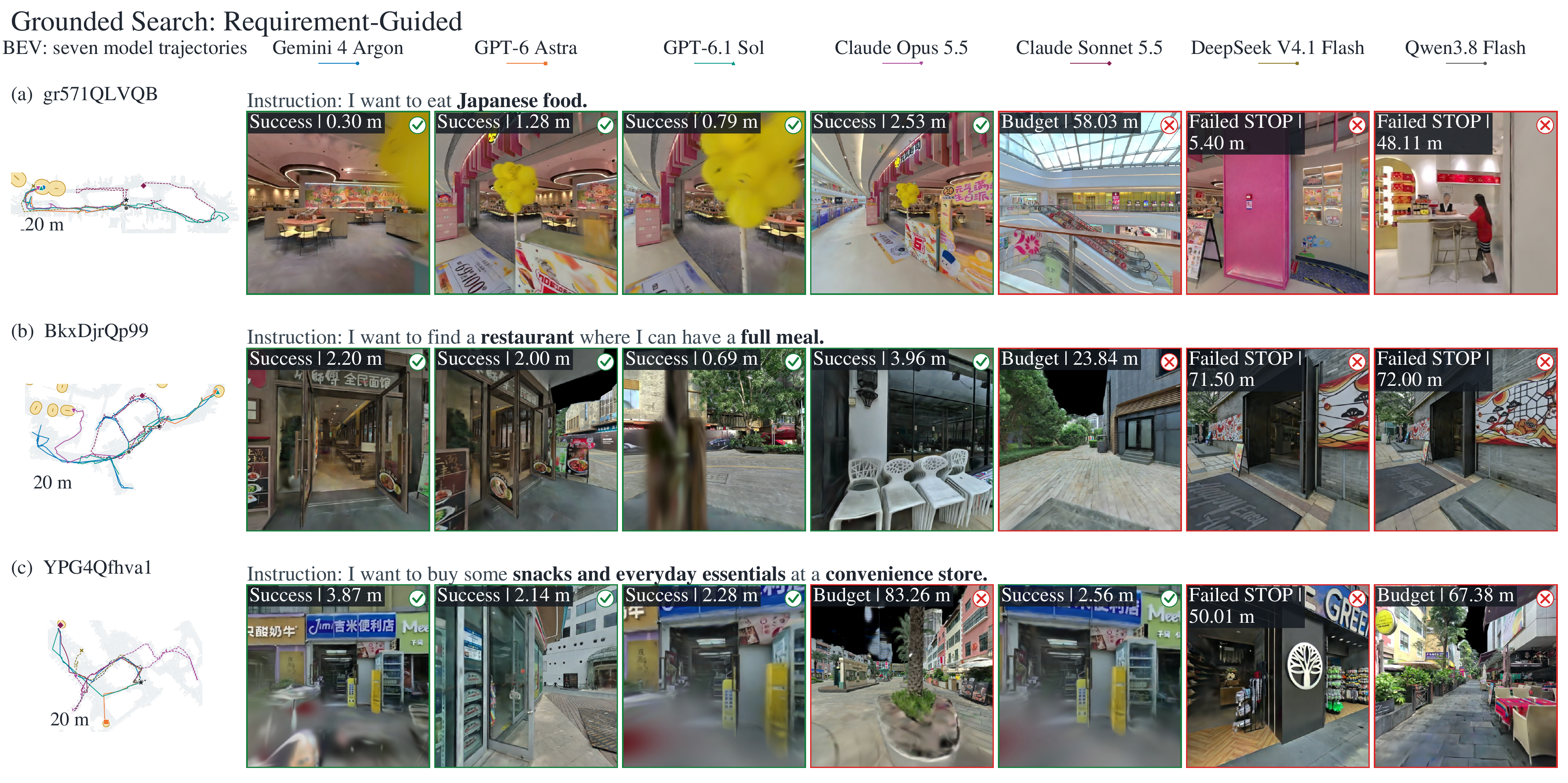}
\caption{\Sub{Requirement-guided} \textbf{search across seven models.} Each row shows a shared episode, with trajectories on the left and terminal front views on the right. Gold marks qualifying target regions. Failed STOP denotes an explicit stop outside these regions; the remaining conventions follow Figure~\ref{fig:tr-description-cases}.}
\label{fig:tr-requirement-cases}
\end{figure}

Figures~\ref{fig:tr-description-cases} and~\ref{fig:tr-requirement-cases} compare all seven models on shared search episodes, pairing executed trajectories with terminal views.
Section~\ref{sec:tr-grounding} examines how models distinguish similar stores, change viewpoints to check visual cues, verify arrival, and choose alternative destinations that meet the same need.
The following cases extend that analysis to memory updates and store-category recognition.

\paragraph{Reversing an earlier rejection in memory.}
In Figure~\ref{fig:tr-description-cases}(a), Gemini 4 Argon initially rules out a storefront because it lacks a long glass display case.
A later memory update records the same storefront as having one, and the model returns to inspect it.
The model corrects the error on reinspection and ultimately locates the target.
The extra visit illustrates how losing evidence for an earlier rejection can lead to redundant search.

\paragraph{A category error persists after a detour.}
In Figure~\ref{fig:tr-requirement-cases}(c), DeepSeek V4.1 Flash detours around a flower bed and reaches a general merchandise store.
It mistakes ordinary product shelving for evidence that the shop is a convenience store.
By contrast, GPT-6 Astra and Claude Sonnet 5.5 verify category-specific convenience-store signage and product displays before stopping at a qualifying target.

\subsection{Area Survey}
\label{app:tr-survey-cases}
The following cases trace how observations and record updates affect exploration, revisits, and mapping.
Decision indices (D) start at 1.
RGB panels show actual model inputs; reference maps are used only for offline analysis.
Revisit distances are NavMesh geodesic distances to fixed POI anchors, with arrivals scored at 5\,m as defined in Sec.~\ref{sec:tr-revisit-metrics}.
The POI-update, completed-visit, and map-revision cases appear in Figures~\ref{fig:tr-survey-case-poi-updates}, \ref{fig:tr-survey-case-visit-records}, and~\ref{fig:tr-survey-case-map-revisions} in Sec.~\ref{sec:tr-spatial-records}.

\subsubsection{Verifying Pending Branches}
\label{app:tr-exploration-cases}
\begin{figure}[H]
\centering
\includegraphics[width=\textwidth]{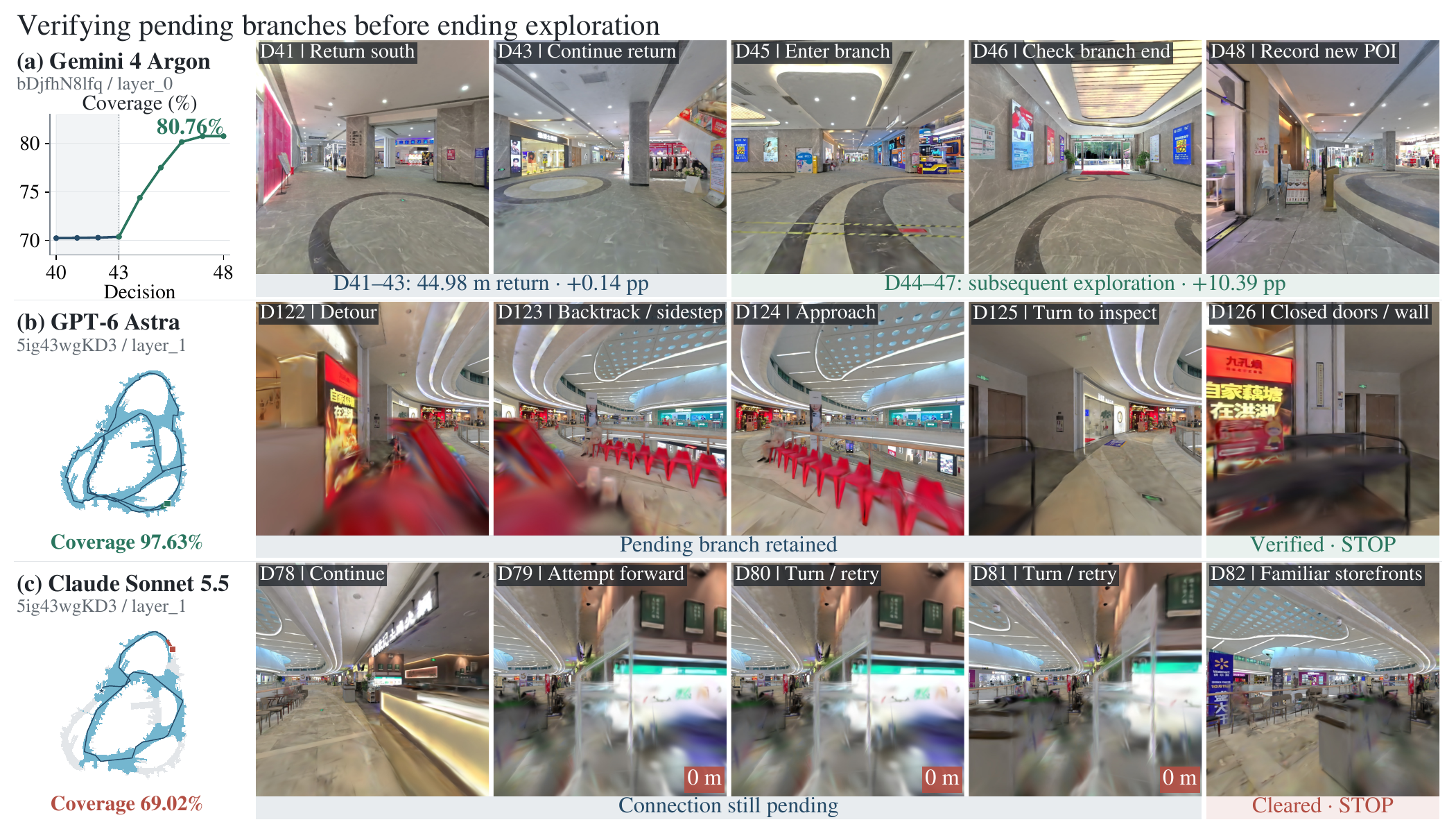}
\caption{\textbf{Verifying pending branches in} \Sub{Free exploration}.
(a) Gemini 4 Argon's return is followed by exploration that adds coverage.
(b) GPT-6 Astra retains a pending branch until inspecting its boundary.
(c) Claude Sonnet 5.5 marks a pending connection as explored after recognizing familiar storefronts.}
\label{fig:tr-survey-case-branches}
\end{figure}

Figure~\ref{fig:tr-survey-case-branches} shows how models handle pending branches before ending \Sub{Free exploration}.
Gemini 4 Argon returns to an unresolved branch and gains additional coverage.
GPT-6 Astra inspects closed doors and a solid wall before stopping, grounding its decision in observations of the remaining boundaries.
Claude Sonnet 5.5 instead treats familiar storefronts as evidence that the remaining connections have been explored, clears its pending tasks, and stops.
The distinction is whether the model verifies pending connections before treating them as resolved.

\subsubsection{Arrival Judgments and Visit Progress}
\label{app:tr-arrival-cases}
\begin{figure}[H]
\centering
\includegraphics[width=\textwidth]{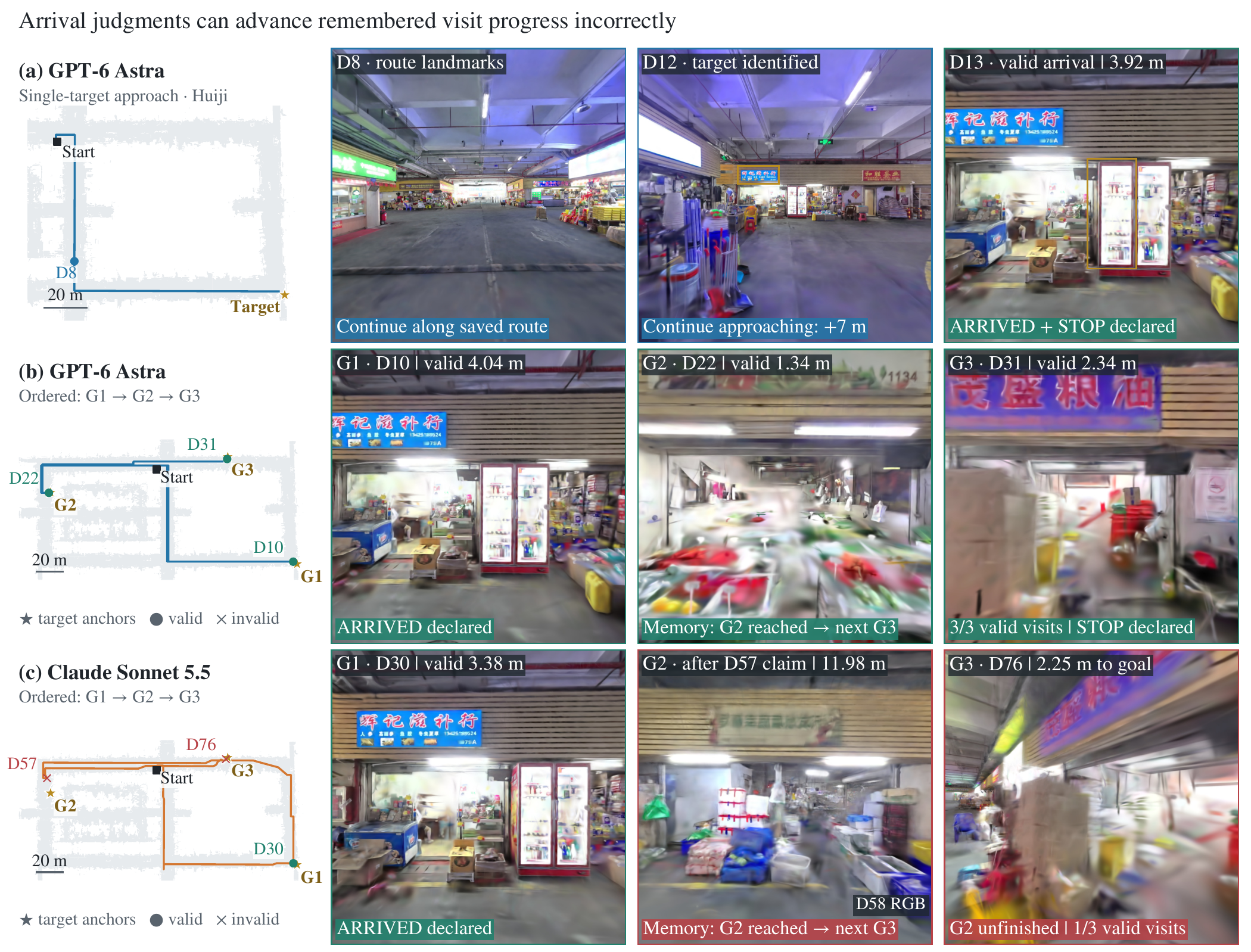}
\caption{\textbf{Arrival judgments and recorded visit progress.}
(a) GPT-6 Astra approaches the recognized target before declaring arrival.
(b) Its ordered revisit completes all three visits.
(c) Claude Sonnet 5.5 records the second target as reached after an invalid declaration, leaving only one visit accepted in order.
The Sonnet panel pairs the declaration after D57 with the next input at D58.
All outcomes use 5\,m scoring.}
\label{fig:tr-survey-case-arrival}
\end{figure}

Recognizing a target visually does not suffice for a valid arrival declaration.
In Figure~\ref{fig:tr-survey-case-arrival}(a), GPT-6 Astra approaches the store after recognizing it and declares \Act{ARRIVED} at 3.92\,m.
In panel (b), all three of its ordered declarations satisfy the 5\,m threshold.
In panel (c), Claude Sonnet 5.5 declares arrival at the second target from 11.98\,m away and marks the visit complete in memory.
It later comes within 2.25\,m of the third target.
With the second stage still incomplete, the scorer accepts only the first of the three ordered visits.
A premature declaration can therefore advance the model's internal record of progress while leaving its score unchanged.

\end{document}